%% file: arxiv.tex
\documentclass{article}

\usepackage{hyperref}
\usepackage[preprint]{icml2027}

\usepackage{amsmath,amssymb,amsfonts,amsthm}
\usepackage{microtype}
\usepackage{graphicx}
\usepackage{booktabs}
\usepackage{multirow}
\usepackage{xcolor}
\usepackage{colortbl}
\usepackage{hyperref}
\usepackage{url}
\usepackage{cleveref}
\usepackage{enumitem}
\usepackage{algorithm}
\usepackage{tikz}
\usetikzlibrary{arrows.meta,shapes,positioning,fit,backgrounds}
\usepackage{caption}
\usepackage{subcaption}
\usepackage{wrapfig}
\usepackage{needspace}
\usepackage{flafter}
\usepackage{placeins}
\usepackage{listings}

\hypersetup{
    colorlinks=true,
    linkcolor=blue!70!black,
    citecolor=blue!70!black,
    urlcolor=blue!70!black,
}

\newcommand{\sysname}{SWE-Xplorer}

\newcommand{\sysnameb}{\textbf{SWE-X}plorer}
\newcommand{\backbone}{{mini-SWE-agent}}
\newcommand{\pathval}{V_{\mathrm{path}}}

\newtheorem*{insight}{Insight}

\definecolor{swexcyan}{HTML}{0072B2}
\definecolor{swexgreen}{rgb}{0.0, 0.6, 0.3}
\definecolor{swexred}{HTML}{A63D40}
\definecolor{trajgit}{HTML}{707070}
\definecolor{trajprompt}{HTML}{9A6700}
\definecolor{trajbg}{RGB}{244,248,253}

\newcommand{\rev}[1]{#1}
\newenvironment{revblock}{\par}{\par}
\DeclareCaptionFont{revcolor}{\color{black}}
\usepackage{xcolor}

\icmltitlerunning{SWE-Xplorer: Scaling Coding Agents through Iterative Tree Search}
\hypersetup{pdftitle={SWE-Xplorer: Scaling Coding Agents through Iterative Tree Search},pdfauthor={Mahir Labib Dihan, Mohammed Eunus Ali, Md Rizwan Parvez}}
\begin{document}
\twocolumn[
  \icmltitle{SWE-Xplorer: Scaling Coding Agents through Iterative Tree Search}
  \begin{icmlauthorlist}
    \icmlauthor{Mahir Labib Dihan}{buet}
    \icmlauthor{Mohammed Eunus Ali}{monash}
    \icmlauthor{Md Rizwan Parvez}{qcri}
  \end{icmlauthorlist}
  \icmlaffiliation{buet}{Department of Computer Science and Engineering,
    Bangladesh University of Engineering and Technology (BUET)}
  \icmlaffiliation{monash}{Faculty of Information Technology, Monash University}
  \icmlaffiliation{qcri}{Qatar Computing Research Institute (QCRI)}
  \icmlkeywords{Coding agents, tree search, test-time scaling, software repair}
  \vskip 0.3in
]
\makeatletter
\global\icml@noticeprintedtrue
\makeatother
{\renewcommand{\thefootnote}{}\footnotetext{%
\textsuperscript{1}Department of Computer Science and Engineering,
Bangladesh University of Engineering and Technology (BUET).
\textsuperscript{2}Faculty of Information Technology, Monash University.
\textsuperscript{3}Qatar Computing Research Institute (QCRI).\\
\texttt{dihan@cse.buet.ac.bd}, \texttt{eunus.ali@monash.edu},
\texttt{mparvez@hbku.edu.qa}.}}

\input{sections/abstract}
\input{icml/sections/intro}
\input{icml/sections/related_work_short}
\input{icml/sections/methodology}
\input{icml/sections/experiments}

\input{icml/sections/conclusion}

\FloatBarrier
\label{preprint:main-end}
\input{icml/statements}

\clearpage
\appendix
\onecolumn
\raggedbottom
\input{icml/sections/related_work}
\input{icml/sections/limitations}
\input{icml/sections/appendix}

\end{document}

%% file: sections/abstract.tex
\begin{abstract}
Test-time scaling is a promising way to improve LLM-based coding agents.
However, giving a coding agent more steps or branches does not always
improve its repairs. We present \sysnameb{}, a tree-search framework that
uses additional compute through repeated search iterations. Each iteration
explores alternative paths, combines information from paths with the same
code state, and selects the most promising paths to continue in the next
iteration. Path scores guide exploration within each iteration, and a final
tournament selects the best patch found during the search.
On SWE-bench Verified (gpt-5-mini), increasing from three to five iterations
improves \sysname{} from 54.6\% to 61.4\%,
while the prior tree-search framework SWE-Search improves from 54.2\% to
54.8\%. \sysname{} achieves this higher accuracy with 64.9\% lower reported
API cost and 32.2\% lower average runtime than SWE-Search.
It achieves a higher resolved rate than strong
single-trajectory agents---Claude Code and OpenHands---while costing less than
either.
Relative to its single-trajectory backbone (mini-SWE-agent), \sysname{} improves resolved rate
with all three evaluated models on both SWE-bench Verified and SWE-bench
Multilingual. These results show that \sysname{} improves repair accuracy
as more compute is allocated to additional search iterations. All our resources are
open-sourced at \url{https://mahirlabibdihan.github.io/SWE-Xplorer/}.
\end{abstract}

%% file: icml/sections/intro.tex
\section{Introduction}
\label{sec:intro}

Effective software debugging is an inherently exploratory process.
It involves reading relevant parts of the codebase, forming and discarding
hypotheses, and sometimes discovering that two lines of investigation
explored independently contain complementary clues that, taken together,
point directly to the fix.
This kind of flexible, multi-threaded investigation is a hallmark of
effective debugging. Single-trajectory coding agents instead follow one
sequence of actions~\citep{yang2024sweagent,wang2024openhands}, making it
difficult to compare alternative lines of investigation or return to an
earlier decision point.

Test-time compute scaling offers a natural remedy: prior work explores
multiple candidate solutions through parallel
rollouts~\citep{ehrlich2025codemonkeys}, sequential
refinement~\citep{kim2026scaling}, and tree
search~\citep{liu2023lats,antoniades2025swesearch,dihan2025weboperator,koh2025tree}, establishing that
exploring alternative repair strategies can outperform a single trajectory.
Tree search supports this exploration by keeping unfinished repair
attempts and letting the agent choose which to extend next.
Paths can share earlier steps, allowing the agent to explore alternatives
without restarting each attempt from the beginning.

However, giving tree search a larger budget does not guarantee better
repairs. At each step, the search must choose which unfinished path to
continue. If a promising path receives a low score at one step, other paths
may be explored first. Under a limited budget, the search may never return
to it, even if its earlier steps were useful. A larger budget also allows
more branches to be created. As the frontier grows, the search can spend
its remaining steps on many unfinished attempts instead of developing a
few promising repairs. Pruning limits the number of paths, but useful
observations from discarded paths may then go unused. These observations
could still help another path find the fix. The challenge is therefore to
focus further search while retaining useful progress and findings from
earlier exploration.

We introduce \sysnameb{}, an \emph{iterative tree-search framework} for
scaling coding agents. It divides the expansion budget into repeated rounds
of search. Each round explores alternative paths and selects the top-$k$
paths for the next round. Larger budgets add more iterations,
allowing further repair attempts that build on earlier progress.
Within each round, \textit{path-level best-first selection} scores recent
actions together, so one low-scoring action need not stop an otherwise
promising path. Before pruning, \textit{cross-path
reconciliation} combines findings from paths with the same code state to
propose a shared next action. For example, paths that inspect
different files without changing the code can use their findings together.

To choose among patches found across iterations,
\textit{deferred termination} records a proposed patch without ending the
search. \textit{Automated solution augmentation} adds edited code states
to the candidate pool even when the agent has not explicitly submitted
them. After search ends, \textit{recursive tournament voting}, adopted
from \citet{kim2026scaling}, compares candidates head-to-head to select
the final patch. The iterative framework builds on earlier work in tree
search, iterative refinement, and reuse of previous findings, including
SWE-Search~\citep{antoniades2025swesearch}, \citet{kim2026scaling}, and
SWE-Replay~\citep{ding2026swereplay}.

\begin{figure*}[t]
    \centering
    \includegraphics[width=1\linewidth]{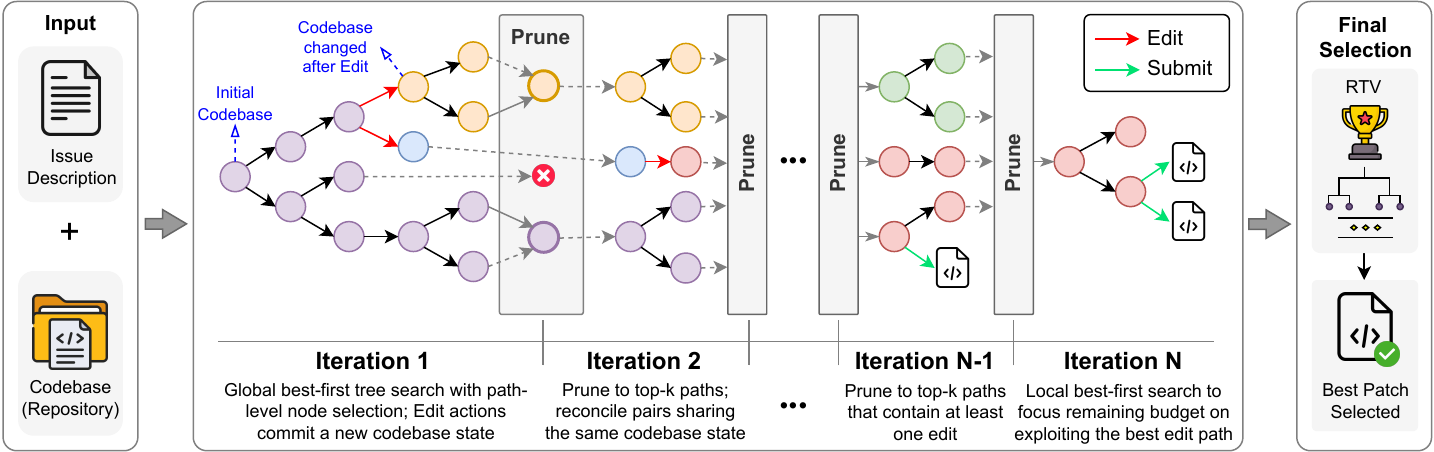}
    \caption{Overview of \sysnameb{}.
    Given an issue description and a codebase, the system divides its search
    budget across a sequence of tree-search iterations to produce a patch.
    At each step, the node with the highest path score is selected for
    expansion.
    Edit actions (red edges) produce a new codebase state; non-edit actions
    leave the codebase unchanged. For example, in Iteration 1 the search
    expands nodes from the root by path score alone; when two expansions
    reach the same codebase state (highlighted), they are reconciled into a
    single merged node before the frontier is pruned to its top-$k$
    survivors, which seed Iteration 2.
    In the final iterations, the search narrows to paths that have made
    at least one edit and focuses on finalizing the fixes found so far
    rather than exploring new directions.
    The resulting patch candidates are passed to Recursive Tournament
    Voting (RTV) for final selection.}
    \label{fig:overview}
\end{figure*}

Our scaling study tests whether additional search iterations improve repair
accuracy. On SWE-bench Verified with gpt-5-mini, increasing from three to
five iterations (budgets 30 to 50) raises \sysname{} from 54.6\% to 61.4\%
($+$6.8 points), while mini-SWE-agent and SWE-Search gain only 1.6 and
0.6 points over the corresponding budgets. To test whether iterative search
uses compute more effectively than independent sampling, we compare
\sysname{} with five independent mini-SWE-agent runs using the same
tournament selector. \sysname{} resolves more tasks (61.4\% versus 57.2\%)
at a lower reported cost per task (\$0.137 versus \$0.158).

We also evaluate \sysname{} on the full 500-task SWE-bench Verified and
300-task SWE-bench Multilingual benchmarks with three backend model
families. Across all six model--benchmark settings, \sysname{} improves
over mini-SWE-agent by 3.0--22.3 percentage points. With DeepSeek-V4-Flash,
it reaches 65.4\% on Verified and 49.33\% on Multilingual. On Verified with
gpt-5-mini, its five-iteration configuration also outperforms SWE-Search
with 64.9\% lower reported API cost and 32.2\% lower average runtime.
It also resolves more tasks than OpenHands and Claude Code at lower
reported API cost.

%% file: icml/sections/related_work_short.tex
\section{Related Work}
\label{sec:related}

\noindent\textbf{Coding agents and test-time scaling.}
SWE-bench~\citep{jimenez2024swebench} has motivated systems that produce one
patch through a single pipeline or interaction trajectory, including SWE-agent
~\citep{yang2024sweagent}, OpenHands~\citep{wang2024openhands}, and
Agentless~\citep{xia2024agentless}. A complementary line of work scales
test-time computation by sampling independent trajectories, refining earlier
solutions, or branching retrospectively from completed runs
~\citep{ehrlich2025codemonkeys,kim2026scaling,ding2026swereplay}. These methods
increase solution diversity, but independent runs repeatedly rediscover the
same repository context, while retrospective branching can exploit an
alternative only after the original trajectory has unfolded. \sysname{}
instead maintains an online tree: alternatives share their common prefix and
compete for subsequent expansions as evidence arrives. In
\citet{kim2026scaling}, fresh rollouts reuse summaries of earlier attempts;
in SWE-Replay, a new rollout resumes an archived prefix. \sysname{} organizes
an active search tree into iterations. Each round continues selected paths
from the previous round and combines findings from paths with the same code
state before pruning. We adopt tournament selection from
\citet{kim2026scaling}; our focus is how the iterative search produces
candidates as the compute budget grows.

\noindent\textbf{Search for language and coding agents.}
Tree of Thoughts~\citep{yao2023tot} and LATS~\citep{liu2023lats} established
tree search as a way to deliberate over language-model decisions. In software
engineering, SWE-Search~\citep{antoniades2025swesearch} applies Monte Carlo
tree search, while DARS~\citep{aggarwal2025dars} revisits consequential action
points through adaptive resampling. \sysname{} uses repeated rounds of
exploration and pruning, with larger budgets adding more rounds. Recent
path scores guide exploration, and reconciliation combines findings across
paths before each pruning step. The final patch is selected after search
ends. Appendix~\ref{app:related}
provides a detailed conceptual comparison.

%% file: icml/sections/methodology.tex
\section{Method}
\label{sec:method}

\sysname{} divides tree search into repeated iterations. Each iteration
starts from the paths selected in the previous round, explores further
actions, combines information from paths with the same code state, and
selects paths for the next round. More compute is used by adding iterations.
Path scoring guides exploration within each round; a tournament chooses
the final patch after search ends.

\subsection{Problem Formulation}

We formulate issue resolution as search over agent--environment interaction
trajectories. A task specifies an issue description $\mathcal{I}$ and an
initial codebase $\mathcal{C}_0$; the goal is to produce a patch that resolves
the issue when applied to $\mathcal{C}_0$. The environment is a sandboxed
checkout of the codebase, which the agent accesses through an action
interface. The agent selects actions $a_1,a_2,\ldots$ from an action space
$\mathcal{A}$ that includes file reads, searches, code edits, test runs, and
patch submission. Executing action $a_t$ produces an observation $o_t$. An
interaction trajectory is therefore an alternating sequence
\[
h_t = (a_1,o_1,a_2,o_2,\ldots,a_t,o_t).
\]

The action type $\tau(a)$ is one of \texttt{read}, \texttt{search},
\texttt{edit}, \texttt{test}, or \texttt{submit}.
Each action executes in a fresh shell with no shared shell-session state;
for example, a directory change in one action does not carry over to the
next. The search models only \texttt{edit} actions as changes to tracked
repository content. Other action types must leave that content unchanged.
State restoration and caching cover tracked files, with limitations for ignored
files and other side effects in Appendix~\ref{sec:limitations}.

\sysname{} represents these trajectories as a rooted tree $\mathcal{T}$.
The root represents the initial codebase with no actions taken. Each other
node $n$ records an action, its resulting observation, a reward $v(n)$,
and the resulting code state. The path from the root to $n$ is the agent's
interaction history at that node. The frontier $\mathcal{F}$ contains the
nodes available for expansion and initially contains only the root.
Expanding a node means generating and executing candidate next actions,
each of which creates a child node.

\subsection{Iteration-Based Search}
\label{sec:iterations}

Each expansion can add several new paths to the frontier. Without pruning,
the search can spread its budget across many unfinished paths rather than
developing promising repairs.
\sysname{} addresses this through a repeatable iteration design: the total
expansion budget $B$ is divided across $N$ iterations of roughly $B/N$
expansions each. Within each iteration, the search ranks paths using the
scores of their recent actions and expands the highest-ranked path.
At each iteration boundary, pruning keeps the top-$k$ paths for the next
round and discards the rest.
Unlike standard beam search, which keeps the top $k$ paths at each tree
level, \sysname{} prunes only at iteration boundaries. This allows paths
of different lengths to compete for expansion within the same iteration.
The next iteration continues from these selected paths rather than
restarting from scratch. Before pruning, reconciliation lets paths with the
same code state combine their findings to propose a shared next action.
Figure~\ref{fig:overview} illustrates this cycle of expansion and pruning.

\textbf{Convergence-forcing.} As the expansion budget runs down, continuing to
follow paths that have not edited the codebase can leave the search with too
few candidate patches.
\sysname{} therefore prioritizes \emph{edit paths}---paths containing at
least one \texttt{edit} action---during the final two iterations. In the
pruning step before iteration $N-1$, edit paths rank first among the $k$
survivors. This gives partial fixes another round of actions. The agent can
inspect their effects, run tests, and revise the code during that round.
The next pruning step can then choose among more developed repair attempts.
Before iteration $N$, the search retains only the best edit path instead of
$k$ paths.
The final iteration then shifts from exploring multiple approaches to
completing the selected repair through \emph{local best-first search}: after
each expansion, it continues with the highest-scoring child that has not
submitted a patch. This keeps the remaining budget on that line of work rather than
moving between branches.

When few expansions remain in the budget, the agent receives an explicit prompt
instructing it to prioritize completing any pending code fix rather than
continuing to explore.
This makes the agent's proposed actions responsive to the remaining budget,
encouraging it to finish a repair in the final expansions.

\subsection{Path-Level Best-First Search}
\label{sec:tree}

To score each action, an action-type-specific LLM evaluator assesses the
action and its resulting observation. The raw score is adjusted using
execution status, file relevance, observation length, edit size, and
semantic similarity to obtain $v(n)$
(Appendix~\ref{app:reward-implementation}). Each node also stores its
action type and accessed files. Children of non-edit actions inherit their
parent's code state; an edit child records the changed state.
To rank frontier nodes, \sysname{} uses a \emph{path score} $\pathval(n)$,
a discounted average of the most recent $W$ node rewards along the
root-to-$n$ path. Limiting the window prevents early
rewards from sustaining a path indefinitely, while discounting older rewards
gives the latest actions more weight. For a non-root node, let
$\ell(n)=\min(W,\mathrm{depth}(n))$. Then
\[
  \pathval(n) =
  \frac{\sum_{i=0}^{\ell(n)-1}\gamma^i v(p_i(n))}
       {\sum_{i=0}^{\ell(n)-1}\gamma^i}.
\]
Here $p_i(n)$ is the $i$-th ancestor of $n$, with $p_0(n)=n$, and $\gamma$
is the discount factor. The unscored root is excluded from the average and
has initial priority $0$ as the sole starting node. At each step, \sysname{}
selects the frontier node $n^*$ with the highest path score.

Before expanding $n^*$, the framework restores its recorded codebase state
via Git if necessary
(Appendix~\ref{app:state-management}). It then generates candidate actions
(Appendix~\ref{sec:actiongen}) and executes each one, reusing a cached
observation when the same action was previously executed from the same
codebase state. Each resulting child node is scored and, unless produced by a
\texttt{Submit} action, added to $\mathcal{F}$. A \texttt{Submit} action
creates a \emph{terminating node}: it ends that trajectory, so the
node is retained as a patch candidate rather than expanded. Other frontier
nodes remain available for expansion.

\begin{insight}[The dead-end problem]
Action-level best-first selection can strand a useful investigation after one
low-scoring step: its frontier node may never rank high enough to be expanded
again. Scoring recent actions together allows the search to continue a path
after one low-scoring action if its other recent actions scored well.
\end{insight}

\subsection{Cross-Path Reconciliation}
\label{sec:merging}

One naive approach to \emph{pruning} at each iteration boundary is to
simply pick the top-$k$ nodes by path score and discard the rest, losing
all investigative findings accumulated along the pruned trajectories.
To maximize information gain from the full frontier before it is narrowed,
\sysname{} applies cross-path reconciliation.
Frontier nodes are grouped into reconcilable pairs, and for each pair the
agent creates a \emph{merged node} informed by the observations along both
trajectories. It replaces the pair in the frontier but has only one structural
parent, so the search structure remains a tree.
Appendix~\ref{app:qualitative} visualizes a complete search tree from an
actual run, including cross-path reconciliation events.

Two nodes $n_A$ and $n_B$ are \emph{reconcilable} if they share the same
codebase state---meaning the tracked repository files have identical
content at both nodes. Equality is detected by Git tree hash
(Appendix~\ref{app:state-management}); it does not establish equality of
ignored files or external process state.
For example, one path may inspect a caller while another inspects a
configuration file. Both can leave the tracked code unchanged, yet their
observations can jointly motivate a next action that neither history alone
suggests. Reconciliation combines that evidence before selecting survivors.
Among all eligible pairs, \sysname{} greedily forms disjoint pairs by \textit{structural
proximity} in the tree, measured as the sum of each node's distance to their
lowest common ancestor, so that trajectories that diverged most recently are
merged together.
The agent receives the shared history up to the common ancestor, followed
by the actions and observations from both branches, and uses this
information to propose the next action.

The synthesized action is executed \emph{once} from the codebase state shared
by $n_A$ and $n_B$, producing a single action--observation pair and resulting
codebase state for the merged node $m$. We do not re-execute the action from
each trajectory. Instead, we evaluate this same realized outcome twice: once
with the history ending at $n_A$ in the reward-model prompt and once with the
history ending at $n_B$. Thus, $r(m \mid n_A)$ and $r(m \mid n_B)$ are two
trajectory-conditioned assessments of one execution, and may differ because
the histories provide different evidence about the action's relevance and
information gain. The merged value is their weighted combination:
\[
  \tilde{v}(m) \;=\; w_A \cdot r(m \mid n_A) \;+\; w_B \cdot r(m \mid n_B),
\]
where $w_X = \pathval(n_X) / (\pathval(n_A) + \pathval(n_B))$.
The merged value serves as $m$'s reward in subsequent path scoring.
The parent of $m$ is whichever of $n_A$ and $n_B$ gives the higher
trajectory-conditioned reward, $r(m \mid n_A)$ or $r(m \mid n_B)$.
The combined histories inform this synthesized step; subsequent ordinary
expansions follow $m$'s single structural lineage. Reconciliation does not
merge code patches or guarantee that every finding from both histories is
retained in later context.

\subsection{Deferred Termination and Solution Selection}
\label{sec:termination}

A common failure mode of coding agents is \emph{termination timing}: the
agent either submits too early or exhausts its budget without submitting at
all. \sysname{} decouples termination \emph{generation} from termination
\emph{execution} throughout the search. Whenever the agent emits a
\texttt{Submit} action, the corresponding terminating node is recorded as a
candidate rather than ending the episode, and exploration continues within
the current iteration. To guard against submitting too early, the search
checks for at least two terminating candidates representing at least one
distinct edited state (Appendix~\ref{sec:iteration-schedule}). This check
occurs only at iteration boundaries, so it does not interrupt a round
already under way. Otherwise, exploration continues to the expansion limit
or until no eligible frontier node remains.

Once exploration ends, \sysname{} applies \emph{automated solution
augmentation}: every unique codebase state produced by an edit action, except the initial codebase, is a potential solution. For any such state that does not already have an explicit \texttt{Submit} candidate, one is programmatically generated. This ensures that adequate fixes the agent reached but never explicitly submitted are not lost due to budget exhaustion.

Given the resulting pool of candidates, selecting by raw reward score alone
is unreliable due to reward model noise and known biases in LLM-based
evaluation~\citep{zheng2023judging}.
Instead, \sysname{} runs \emph{recursive tournament voting}~\citep{kim2026scaling}. Candidates are
pre-sorted using a composite score that considers their reward, discovery order, provenance (agent-generated or automatically augmented), and path
score. The top-ranked candidates enter a bracket, and an LLM
judge compares pairs head-to-head based on a structured trajectory summary
(root cause, files changed, fix strategy, regression risk).
Winners advance until a single candidate remains.

%% file: icml/sections/experiments.tex
\section{Experiments}
\label{sec:experiments}

\input{icml/tables/language_breakdown}

\subsection{Experimental Setup}
\label{sec:setup}

\textbf{Benchmarks.}
We evaluate \sysname{} on SWE-bench Verified~\citep{jimenez2024swebench}
and SWE-bench Multilingual~\citep{yang2026swe}.
SWE-bench Verified contains 500 real GitHub issues drawn from popular Python
repositories, each paired with a test suite that programmatically verifies
whether a submitted patch resolves the issue.
SWE-bench Multilingual contains 300 issues spanning multiple programming
languages; we use it to test whether gains transfer beyond Python.
The benchmark measures the \emph{resolved rate}: the fraction of issues for
which the submitted patch causes all associated tests to pass.

\textbf{Implementation.}
\sysname{} uses \backbone{}~\citep{yang2024sweagent} as its action agent. Within each experimental configuration, the same language model is used for action generation, cross-path reconciliation, and tournament voting. Unless otherwise stated, this model is gpt-5-mini. We also evaluate Qwen-2.5-7B~\citep{qwen2.5} and DeepSeek-V4-Flash~\citep{xu2026deepseek} in these roles.
For reward scoring, we use Qwen-2.5-7B as a lightweight evaluator, keeping the evaluator fixed across model configurations while limiting scoring cost. We use \emph{test-time budget} as the common term throughout: it counts interaction steps for a single-trajectory agent and tree expansions for a tree-search agent. Unless otherwise stated, \sysname{} uses a branching factor $b = 2$, frontier size $k = 4$, $N = 5$ iterations, and an expansion budget of $B = 50$ per task (10 expansions per iteration). Hyperparameters are detailed in Appendix~\ref{app:impl}. Coding-agent prompts are provided in Appendix~\ref{app:prompt}.

\textbf{Baselines.}
We compare \sysname{} against mini-SWE-agent running as a single-trajectory
agent with the same model and the same nominal test-time budget of 50.
This comparison keeps the underlying agent model and numeric budget fixed;
because each tree expansion samples up to $b$ actions and invokes a reward
model, it is not a token- or API-call-matched comparison.
\rev{For a cost-matched comparison, we add \emph{best-of-$k$}: $k$ independent
mini-SWE-agent runs whose final patch is chosen by the same recursive
tournament voting as \sysname{} (Section~\ref{sec:cost}).}
We also evaluate SWE-Search~\citep{antoniades2025swesearch} as a tree-search
baseline on SWE-bench Verified with gpt-5-mini, an expansion budget of 50,
and branching factor 2, matching these settings in \sysname{}. 
We additionally include OpenHands~\citep{wang2024openhands}, OpenCode~\citep{opencode}, and
Claude Code~\citep{claudecode} in the cost--performance comparison. 


\rev{\textbf{Cost accounting.}
Reported API costs include action generation, reconciliation, candidate
summaries, and tournament selection. Self-hosted reward inference is assigned
zero monetary cost; Appendix~\ref{app:token-usage} reports token usage.
API expenditure does not measure total inference compute or
deployment cost.}

\subsection{Main Results}
\label{sec:results}

Table~\ref{tab:language-breakdown}'s Overall rows report resolved rates on
SWE-bench Verified and SWE-bench Multilingual.
\sysname{} outperforms the single-trajectory mini-SWE-agent baseline for
each evaluated model.
With gpt-5-mini, \sysname{} achieves \textbf{61.4\%} against
53.2\% for the baseline ($+$8.2 points).
With Qwen-2.5-7B, \sysname{} achieves \textbf{4.2\%} versus 1.0\%
($+$3.2 points); because both values are low, we do not draw a strong
conclusion from this configuration alone.
With DeepSeek-V4-Flash, \sysname{} achieves \textbf{65.4\%}
against 54.0\% ($+$11.4 points), demonstrating that the gains transfer across
model families.
Across the three Verified difficulty tiers with at least 42 tasks,
gpt-5-mini gains 6.2, 10.3, and 4.8 points, respectively. DeepSeek-V4-Flash also gains
in each of these tiers; the $>$4-hour tier has only three tasks.

The gains also extend across languages. On SWE-bench
Multilingual, \sysname{} improves gpt-5-mini from 26.0\% to 43.33\%
($+$17.33 points) and DeepSeek-V4-Flash from 27.0\% to 49.33\%
($+$22.33 points). Both gains are larger than their corresponding gains on
SWE-bench Verified, indicating that the search procedure remains useful when
repository languages and toolchains vary. The Qwen result also rises from
0.0\% to 3.00\%.
In Table~\ref{tab:language-breakdown}'s per-language rows,
gpt-5-mini improves in all nine Multilingual languages ($+$2.3 to
$+$37.2 points); DeepSeek-V4-Flash improves in eight, with Ruby the
exception (45.5\% vs.\ 50.0\%, $n=44$). Some subgroups are small, so
the individual differences are descriptive rather than conclusive.

These results indicate that iterative tree search with path-level selection
and cross-path reconciliation can extract more value from a fixed nominal
test-time budget than a single-trajectory agent, at the cost of additional branching
and scoring calls per expansion.

\subsection{Scaling Analysis}
\label{sec:scaling}

\begin{figure}[t]

  \centering
  \includegraphics[width=0.95\linewidth]{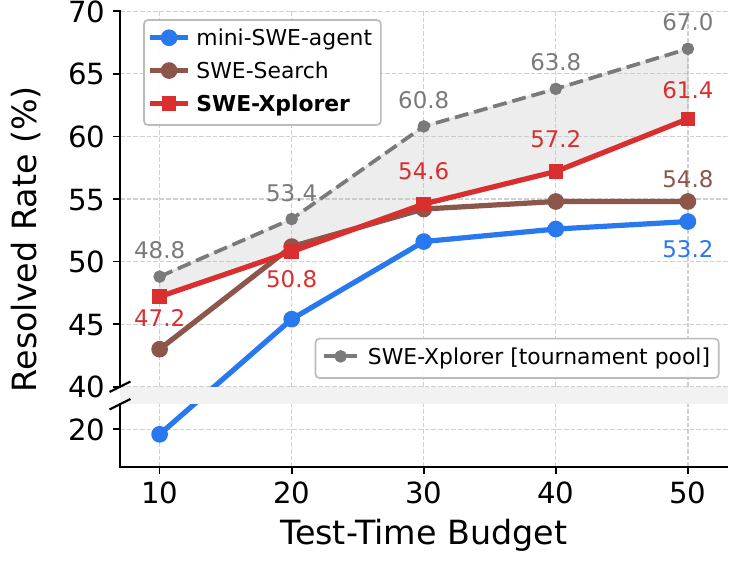}
  \caption{Resolved rate by test-time budget on SWE-bench Verified
  (gpt-5-mini). The dashed line is the candidate-pool ceiling:
  the rate if a resolving patch in the tournament pool were always chosen.}
  \label{fig:scaling}
  \vspace{-10pt}
\end{figure}

We test whether \sysname{} improves repair accuracy as more search iterations
are added. Each iteration receives 10 expansions, so budgets 10 to 50 use
one to five iterations. We compare against mini-SWE-agent and SWE-Search
over the same nominal budgets on SWE-bench Verified with gpt-5-mini
(Figure~\ref{fig:scaling}).

mini-SWE-agent improves sharply from
19.6\% at a budget of 10 to 51.6\% at 30, but then reaches only 52.6\% at 40
and 53.2\% at 50. SWE-Search follows a similar pattern: it rises from 43.0\%
at 10 to 54.2\% at 30, then plateaus at 54.8\% for both 40 and 50. Thus, from
a budget of 30 to 50, mini-SWE-agent and SWE-Search gain only 1.6 and 0.6
percentage points, respectively.

\sysname{} resolves 47.2\% at a budget of 10 and is level with SWE-Search
through 20 (50.8\% vs 51.2\%). With three, four, and five iterations, it
resolves 54.6\%, 57.2\%, and 61.4\%, respectively. The two additional
iterations give a 6.8-point gain, while the baselines gain 1.6 and 0.6 points
over the corresponding budgets. These results support the framework's
ability to use additional compute over the tested range. Since iteration
count and total budget increase together, this study does not isolate the
effect of iteration count at a fixed budget.

\textit{Is the search re-ranking a fixed pool, or finding new solutions?} To answer
this, we compute the candidate-pool ceiling shown in
Figure~\ref{fig:scaling}.
At each budget, a task counts as solvable if any candidate entering the first
tournament round resolves it. The ceiling rises from 48.8\% at budget 10 to
67.0\% at 50, including a rise from 60.8\% to 67.0\% between budgets 30
and 50. The continued increase shows that additional exploration brings
resolving patches into the candidate pool as the budget grows. Figure~\ref{fig:tree-scaling} in Appendix~\ref{app:tree-scaling} makes the
same point on a single issue, showing one instance's complete search tree at
all five budgets: it fails at 10 through 40 and resolves only at 50, as each
added iteration buys further distinct edit attempts to compare.


\subsection{Cost and Runtime Analysis}
\label{sec:cost}

\begin{figure}[t]

  \centering
  \includegraphics[width=0.95\linewidth]{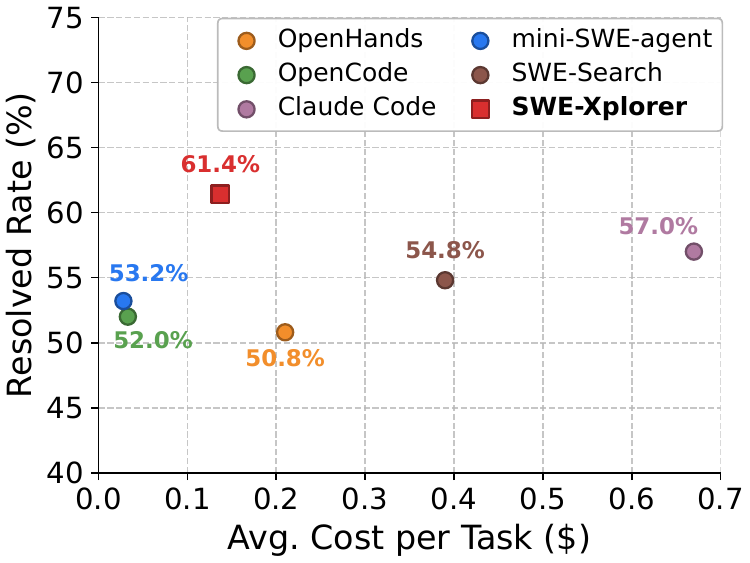}
  \caption{Resolved rate vs average cost per task on SWE-bench Verified
  (gpt-5-mini, budget 50). Both tree-search methods use branching
  factor 2.}
  \label{fig:cost-performance}
\end{figure}
\noindent\textbf{Cost--accuracy tradeoff.}
Figure~\ref{fig:cost-performance} places \sysname{} at 61.4\% resolved rate
and \rev{\$0.137} per task. This is a fivefold cost increase over its mini-SWE-agent
backbone (\$0.028), but the additional \rev{\$0.109} raises performance from 53.2\%
to 61.4\% ($+$8.2 points). Among the stronger single-trajectory agents,
\sysname{} achieves a higher resolved rate than OpenHands (\$0.21) and Claude
Code (\$0.67) while costing less than either; Claude Code reaches 57.0\% at
approximately 4.8$\times$ the cost. mini-SWE-agent and OpenCode (52.0\% at
\$0.033) remain cheaper, lower-performance alternatives.
Thus, the search
overhead yields a favorable tradeoff relative to agents with comparable
performance. Table~\ref{tab:scaling-cost} tracks all three quantities as
the budget grows. Over the five tested budgets, cost and runtime are
approximately linear in the expansion limit, at roughly
\$0.0029 and 0.37 minutes per expansion ($R^2 = 0.97$ and $0.98$ for a fit
through the origin). This empirical fit is not an asymptotic complexity
guarantee: histories and the number of edited states can grow with search.
Frontier pruning and tournament size are explicitly limited
(Table~\ref{tab:hyperparameters}). At the $N-1=4$ boundaries between
iterations, reconciliation runs and the frontier is pruned to at most $k=4$
nodes; it can grow between boundaries. The tournament compares at most $2k=8$ candidates however
many the search produced. The 4.9$\times$ rise in cost and runtime from a
budget of 10 to 50 therefore buys 14.2 points of resolved rate at a stable
marginal price.

\input{icml/tables/scaling_cost}
\noindent\textbf{Runtime tradeoff.}
Against SWE-Search with the same model, expansion limit, and branching
factor, \sysname{} improves resolved rate from 54.8\% to 61.4\% while
reducing average cost from \$0.390 to \$0.137 (64.9\%) and runtime from
27.03 to 18.32 minutes (32.2\%). The shared limit does not mean equal
realized search effort: SWE-Search records 40.9 expansions per task, versus
30.1 for \sysname{} (Table~\ref{tab:scaling-cost}). \sysname{} builds its
search on the simple \backbone{} action agent. It checks whether enough
terminating candidates have accumulated at iteration boundaries, allowing
the search to stop before exhausting its expansion budget
(Section~\ref{sec:termination}). SWE-Search uses a custom layer to track and
reverse file changes; \sysname{} uses lightweight version control for state
restoration instead (Appendix~\ref{app:state-management}). It also reuses
cached observations for repeated $(\text{state},\text{action})$ pairs
(Appendix~\ref{app:reconciliation-value}). The
boundary-based stopping rule helps explain the lower average expansion count;
the simple action agent, lightweight state restoration, and caching may also
limit overhead. These results do not measure the cost or runtime savings from
each design choice separately.

\begin{revblock}

\begin{figure}[t]

  \centering
  \includegraphics[width=0.95\linewidth]{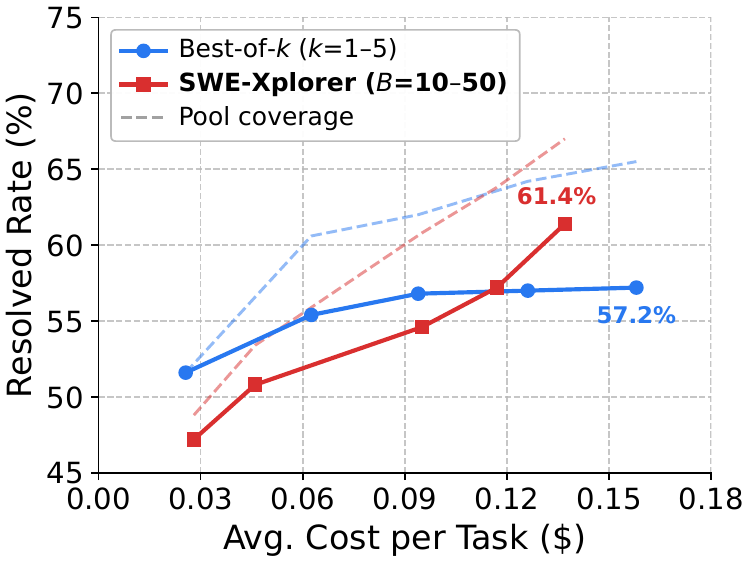}

  \caption{Resolved rate (solid) and candidate-pool coverage (dashed) vs
  average cost per task on SWE-bench Verified (gpt-5-mini). \sysname{}
  varies the expansion budget $B$; best-of-$k$ selects among $k$
  independent mini-SWE-agent runs with the same tournament.}
  \label{fig:matched-cost}
\end{figure}
\noindent\textbf{Matched-cost comparison with independent sampling.}
We compare \sysname{} with best-of-$k$: $k$ independent mini-SWE-agent
runs using the same recursive tournament voting. Each run
is limited to 30 steps, matching \sysname{}'s per-path depth
limit, and reported costs include tournament selection.
Figure~\ref{fig:matched-cost} shows that independent sampling is more
cost-efficient at low budgets: best-of-2 resolves 55.4\% of tasks at
\$0.063, compared with 54.6\% at \$0.095 for \sysname{} with budget 30.
However, increasing the number of independent runs from two to five
raises the resolved rate by only 1.8 points, to 57.2\% at
\$0.158. \sysname{} reaches 61.4\% at \$0.137, exceeding best-of-5
by 4.2 points at 13.3\% lower reported cost.
Candidate-pool coverage also supports the value of continued search:
\sysname{}'s coverage rises from 60.8\% to 67.0\% between budgets 30 and
50, while best-of-$k$ coverage rises from 60.6\% to 65.5\% between two
and five runs. Higher coverage supports improved candidate discovery,
although final accuracy also depends on selection errors in each pool.
Using the same tournament procedure controls the selection mechanism;
it does not equalize its errors across different candidate pools.

\end{revblock}


\subsection{Ablation Study}
\label{sec:ablation}
\input{icml/tables/ablation}
Table~\ref{tab:ablation} reports one-at-a-time ablations on the full
SWE-bench Verified benchmark using gpt-5-mini. Each row disables
one mechanism: \emph{w/o cross-path reconciliation} takes the top-$k$
frontier nodes directly instead of merging same-state branches; \emph{w/o deferred termination} applies the
stopping check as soon as the threshold is met instead of deferring it to
the next iteration boundary; \emph{w/o recursive tournament voting} submits the
candidate ranked highest 
by reward alone;
\emph{w/o path-level selection} ranks the frontier by each node's own
reward rather than its path score $\pathval(n)$.
Path-level selection has the largest observed difference ($-$6.2 points).
Removing reconciliation or deferred termination reduces resolved rate by
3.2 points; the other observed differences range from 1.2 to 3.0 points.
Each configuration was run once. These differences are conditional on the
remaining components and should not be interpreted as additive or as
established run-to-run effects. In particular, the reconciliation ablation
removes its synthesis and scoring calls without reallocating that work to
ordinary expansion. It therefore measures the effect of disabling the
operation, but does not isolate evidence synthesis from the additional
computation. Comparing with same-state deduplication at matched cost would
help isolate this effect.


\subsection{Error Analysis}
\label{sec:error-analysis}
\input{icml/tables/tournament_accuracy}

Figure~\ref{fig:scaling} also exposes a selection gap: the candidate-pool
ceiling exceeds the reported resolved rate by 1.6 points at budget 10 and
5.6 points at 50. These are tasks for which the search finds a resolving
patch but the final selection chooses another candidate. The widening gap
points to candidate selection as a source of remaining error. Recursive tournament voting selects the final patch through pairwise
comparisons. At a budget of 50, we assess this selection step by comparing
each judge decision with the held-out harness verdicts for pairs where exactly one
candidate resolves the issue; pairs where both or neither resolve it do not
have a correct choice.
Across 359 discriminative comparisons, the judge advances the resolving
candidate 290 times (80.8\%; Table~\ref{tab:tournament-accuracy}). Accuracy
is similar across rounds, but a wrong choice can eliminate a correct patch
before the final vote. Such errors help explain the gap in Figure~\ref{fig:scaling}
and point to better candidate selection as an avenue for improvement.
Appendix~\ref{app:failure-modes} further classifies unresolved instances
across all evaluated agents by empty submissions and incorrect patches.

%% file: icml/tables/language_breakdown.tex
\begin{table*}[t]
\centering
\caption{Resolved rate (\%, mini-SWE-agent / \sysname{}) across all
three backbones, broken down by SWE-bench Verified's official difficulty
tier (Python only) and by each of SWE-bench Multilingual's nine
implementation languages.}
\label{tab:language-breakdown}
\small
\begin{tabular}{c ll r ccc}
\toprule
& & & & \multicolumn{3}{c}{\textbf{Resolved rate (\%): mini-SWE-agent / \textcolor{swexgreen}{\sysname{}}}} \\
\cmidrule(lr){5-7}
& \textbf{Language} & \textbf{Difficulty} & \textbf{$n$} & \textbf{gpt-5-mini} & \textbf{Qwen-2.5-7B} & \textbf{DeepSeek-V4-Flash} \\
\midrule
\multirow{5}{*}{\rotatebox{90}{Verified}} & \tikz[remember picture,overlay,baseline]{\coordinate (vlinetop);}\multirow{5}{*}{Python} & $<$15 min fix   & 194 & 71.1 / \textbf{77.3} & 2.1 / \textbf{9.8}  & 74.7 / \textbf{81.4} \\
 & & 15 min--1 hour & 261 & 46.4 / \textbf{56.7} & 0.4 / \textbf{0.8}  & 46.0 / \textbf{61.7} \\
 & & 1--4 hours     & 42  & 16.7 / \textbf{21.4} & 0.0 / 0.0           & 11.9 / \textbf{16.7} \\
 & & $>$4 hours     & 3   & 0.0 / 0.0             & 0.0 / 0.0           & 0.0 / \textbf{33.3} \\
\cmidrule(l){3-7}
\noalign{\vskip-\belowrulesep}
\rowcolor{black!5}[4pt][8pt]
\cellcolor{white} & & \rule[-0.8ex]{0pt}{3.2ex}Overall & 500 & 53.2 / \textcolor{swexgreen}{\textbf{61.4}} & 1.0 / \textcolor{swexgreen}{\textbf{4.2}}  & 54.0 / \textcolor{swexgreen}{\textbf{65.4}} \\
\noalign{\vskip-\aboverulesep}
\midrule
\multirow{10}{*}{\rotatebox{90}{Multilingual}} & Ruby        &   & 44  & 36.4 / \textbf{43.2} & 0.0 / \textbf{2.3}  & \textbf{50.0} / 45.5 \\
 & Java        &   & 43  & 20.9 / \textbf{51.2} & 0.0 / \textbf{2.3}  & 18.6 / \textbf{41.9} \\
 & PHP         &   & 43  & 16.3 / \textbf{53.5} & 0.0 / 0.0           & 16.3 / \textbf{58.1} \\
 & Rust        &   & 43  & 44.2 / \textbf{46.5} & 0.0 / \textbf{2.3}  & 39.5 / \textbf{58.1} \\
 & Go          &   & 42  & 14.3 / \textbf{26.2} & 0.0 / 0.0           & 14.3 / \textbf{35.7} \\
 & JavaScript  &   & 33  & 21.2 / \textbf{48.5} & 0.0 / 0.0           & 30.3 / \textbf{54.5} \\
 & C           &   & 30  & 33.3 / \textbf{43.3} & 0.0 / 0.0           & 26.7 / \textbf{56.7} \\
 & C++         &   & 12  & 16.7 / \textbf{25.0} & 0.0 / \textbf{50.0} & 16.7 / \textbf{50.0} \\
 & TypeScript  &   & 10  & 20.0 / \textbf{30.0} & 0.0 / 0.0           & 10.0 / \textbf{40.0} \\
\cmidrule(l){2-7}
\noalign{\vskip-\belowrulesep}
\rowcolor{black!5}[4pt][8pt]
\cellcolor{white} & \tikz[remember picture,overlay,baseline]{\coordinate (vlinebot);}\rule[-0.8ex]{0pt}{3.2ex}Overall &   & 300 & 26.0 / \textcolor{swexgreen}{\textbf{43.3}} & 0.0 / \textcolor{swexgreen}{\textbf{3.0}} & 27.0 / \textcolor{swexgreen}{\textbf{49.3}} \\
\noalign{\vskip-\aboverulesep}
\bottomrule
\end{tabular}
\begin{tikzpicture}[remember picture,overlay]
\draw[thin] ([xshift=-4pt,yshift=1.1em]vlinetop.north) -- ([xshift=-4pt,yshift=-0.3em]vlinebot.south);
\end{tikzpicture}
\end{table*}

%% file: icml/tables/scaling_cost.tex
\begin{table}[t]

  \centering

  \caption{Resolved rate, average cost, and average runtime per task as the
  test-time budget grows on SWE-bench Verified (gpt-5-mini).
  Budget is the expansion limit; SWE-Search is shown at 50. Avg. exp. is the mean
  number of recorded expansions over all 500 tasks.}
  \label{tab:scaling-cost}
  \footnotesize
  \setlength{\tabcolsep}{3pt}
  \resizebox{\linewidth}{!}{%
  \begin{tabular}{lccccc}
    \toprule
    \textbf{Agent} & \textbf{Budget} & \textbf{Avg.} & \textbf{Resolved}
      & \textbf{Cost} & \textbf{Time} \\
    & & \textbf{exp.} & \textbf{(\%)} & \textbf{(\$/task)} & \textbf{(min/task)} \\
    \midrule
    SWE-Search & 50 & 40.9 & 54.8 & 0.390 & 27.03 \\
    \midrule
    \multirow{5}{*}{{\sysname{}}}
      & 10 & 9.0 & 47.2 & 0.028 & 3.72 \\
      & 20 & 14.3 & 50.8 & 0.046 & 5.96 \\
      & 30 & 24.0 & 54.6 & 0.095 & 12.36 \\
      & 40 & 28.0 & 57.2 & 0.117 & 15.28 \\
      & \textbf{50} & \textbf{30.1} & \textbf{61.4} & \textbf{0.137} & \textbf{18.32} \\
    \bottomrule
  \end{tabular}
  }
\end{table}

%% file: icml/tables/ablation.tex
\begin{table}[t]
  \centering
  \caption{Ablation study on SWE-bench Verified with gpt-5-mini.
  $\Delta$ is relative to \sysname{} (full).}
  \label{tab:ablation}
  \resizebox{\linewidth}{!}{%
  \begin{tabular}{lcc}
    \toprule
    \textbf{Configuration} & \textbf{SR (\%)} & \textbf{$\Delta$} \\
    \midrule
    mini-SWE-agent                                      & 53.2 & $-$8.2 \\
    \midrule
  {\sysname{} (full)}                                   & {\textbf{61.4}} & --- \\
    \quad w/o cross-path reconciliation                 & 58.2 & $-$3.2 \\
    \quad w/o deferred termination                      & 58.2 & $-$3.2 \\
    \quad w/o automated solution augmentation           & 60.2 & $-$1.2 \\
    \quad w/o recursive tournament voting               & 59.6 & $-$1.8 \\
    \quad w/o convergence-forcing                       & 58.4 & $-$3.0 \\
    \quad w/o path-level selection                      & 55.2 & $-$6.2 \\
    \bottomrule
  \end{tabular}
  }

\end{table}

%% file: icml/tables/tournament_accuracy.tex
\begin{table}[!htbp]
\centering

\caption{Tournament judge accuracy on discriminative pairs, where exactly
one candidate passes the harness (SWE-bench Verified, gpt-5-mini,
budget 50).}
\label{tab:tournament-accuracy}
\begin{tabular}{lcc}
\toprule
& \textbf{Discriminative} & \textbf{Judge} \\
& \textbf{pairs} & \textbf{accuracy} \\
\midrule
Round 1        & 204 & 79.9\% \\
Round 2        & 100 & 83.0\% \\
Round 3        & 55  & 80.0\% \\
\midrule
All rounds     & 359 & \textbf{80.8\%} \\
\bottomrule
\end{tabular}
\end{table}

%% file: icml/sections/conclusion.tex
\section{Conclusion}
\label{sec:conclusion}

We presented \sysname{}, an iterative tree-search framework for autonomous
issue resolution. Each iteration explores promising paths, combines
findings from paths with the same code state, and selects paths for the
next round. Path scoring and reconciliation support this repeated search.
It consistently improves over its single-trajectory backbone across three
model families on SWE-bench Verified and SWE-bench Multilingual, showing
that the benefits extend across models and beyond Python repositories.
On SWE-bench Verified with gpt-5-mini, increasing from three to five
iterations (budgets 30 to 50) improves accuracy from 54.6\% to 61.4\%, while
mini-SWE-agent and SWE-Search gain 1.6 and 0.6 points over the corresponding
budgets. The candidate pool also contains resolving patches for more tasks
as the budget grows. These results support iterative search as a way to
use additional compute for better repairs over the tested range.

%% file: icml/statements.tex
\section*{Impact Statement}
This work studies automated software repair. More capable coding agents
may reduce maintenance effort, but generated patches can still be incorrect
or introduce unintended behavior. They require testing and review before
deployment. Larger search budgets also increase inference and execution
costs; the paper reports accuracy, API expenditure, and runtime to make
these tradeoffs visible.

\section*{AI Disclosure Statement}
We used generative AI tools to assist with manuscript revision and the
development of analysis and plotting scripts. AI-assisted analyses and
figures were checked against recorded experiment outputs and candidate
evaluations, and comparisons with prior work were checked against the
cited papers. The authors take full responsibility for the final
manuscript, code, and reported results.

%% file: icml/sections/related_work.tex
\clearpage
\section{Extended Related Work}
\label{app:related}

\paragraph{SWE-bench and coding agent frameworks.}
SWE-bench~\citep{jimenez2024swebench} defines the task of resolving real
GitHub issues as a patch-generation problem evaluated against hidden test
suites, and has become the standard benchmark for autonomous software
engineering.
Early agents such as SWE-agent~\citep{yang2024sweagent} adopt a ReAct-style
loop~\citep{yao2023react} over a specialized shell interface.
OpenHands~\citep{wang2024openhands} provides a general platform in which
software agents edit code and interact with a sandboxed command line.
Agentless~\citep{xia2024agentless} decouples file localization from patch
generation, using retrieval as a preprocessing step.
\backbone{}, the single-step agent underlying \sysname{}, is a lightweight
ReAct agent that serves as the backbone for our tree search.
These frameworks all operate as single-trajectory systems; \sysname{} wraps
such an agent in a search procedure that enables genuine multi-strategy
exploration without modifying the agent itself.

\paragraph{Test-time compute scaling for agentic coding.}
Scaling inference compute rather than model parameters has emerged as a
powerful strategy for both reasoning~\citep{snell2024scaling} and agentic
tasks.
CodeMonkeys~\citep{ehrlich2025codemonkeys} demonstrates both serial and
parallel test-time scaling on SWE-bench by sampling multiple iterative
editing trajectories and selecting among their candidate patches.
SWE-Replay~\citep{ding2026swereplay} reduces the redundancy of independent
rollouts by recycling earlier trajectories and selectively branching from
critical intermediate steps.  This is closely related to our use of shared
prefixes, but SWE-Replay branches retrospectively from archived trials,
whereas \sysname{} constructs and scores an online search tree and can
reconcile evidence across concurrent frontier paths.
\citet{kim2026scaling} systematically study test-time scaling for coding
agents, identifying two complementary paradigms: \emph{parallel scaling},
which runs multiple independent rollouts and selects the best result, and
\emph{sequential scaling}, which conditions successive rounds on information
from earlier attempts.
Their Parallel-Distill-Refine procedure starts fresh rollouts conditioned on
selected summaries from earlier iterations and combines this with recursive
tournament voting. This already allows evidence from multiple attempts to
guide a later one. \sysname{} uses the same tournament idea for final
selection, but generates candidates through repeated rounds of tree search.
Each round extends selected paths from the previous one, combines findings
from paths with the same code state, and prunes the frontier for the next
round. This is a different search procedure, rather than a claim that
iterative refinement or information sharing is new. We do not empirically
compare against their full iterative method.

\paragraph{Tree search for coding and language agents.}
The closest coding-agent search systems are
SWE-Search~\citep{antoniades2025swesearch}, which applies Monte Carlo Tree
Search to SWE-bench, and DARS~\citep{aggarwal2025dars}, which adaptively
branches completed trajectories at consequential action points using their
execution feedback.
SWE-Search manages codebase state through a custom framework-internal layer
that tracks and reverses file modifications programmatically.
\sysname{} delegates state management to Git instead, making state
restoration a \texttt{git checkout} of a recorded commit for tracked files.
Ignored files and effects outside the checkout require additional handling
(Appendix~\ref{sec:limitations}).
Beyond state management, \sysname{} organizes search into iterations,
supported by path-level selection and cross-path reconciliation.
In particular, DARS traverses alternatives
depth-first after observing a completed trajectory, while \sysname{} maintains
a scored frontier and explicitly synthesizes compatible live branches before
pruning.
Our evaluation also compares these complete systems empirically:
with gpt-5-mini, an expansion budget of 50, and branching factor 2 on
SWE-bench Verified, \sysname{} achieves higher resolved rate with lower
average cost and runtime than SWE-Search (Section~\ref{sec:cost}).
The comparison does not attribute these differences to state management alone.

More broadly, Tree of Thoughts~\citep{yao2023tot} applies deliberate search
to multi-step reasoning, and LATS~\citep{liu2023lats} adapts Monte Carlo
Tree Search to language-model agents using self-reflection as the value
signal.
Concurrent work on Bidirectional Evolutionary Search
(BES)~\citep{xu2026bes} recombines partial reasoning trajectories through
evolutionary operators such as combination, translocation, and crossover.
This is conceptually related to cross-path reconciliation, but BES edits
abstract trajectory segments in a general search framework, whereas
\sysname{} reconciles compatible live coding-agent branches grounded in a
shared repository state and uses each merged node as a joint representative
during frontier pruning.
In web navigation, WebOperator~\citep{dihan2025weboperator} applies best-first
search and introduces context variation, action deduplication, and
format-transparent retry---three techniques we adopt and extend
(Section~\ref{sec:tree}).
Our focus is iterative tree search that uses larger budgets by adding
rounds of exploration, information sharing, and path selection.

%% file: icml/sections/limitations.tex
\section{Limitations}
\label{sec:limitations}

\noindent\textbf{Compute overhead and comparison scope.}
Despite achieving higher accuracy at lower cost and runtime than the evaluated
SWE-Search configuration, \sysname{} costs 5$\times$ as much and takes approximately
7.6$\times$ as long as mini-SWE-agent on SWE-bench Verified with
gpt-5-mini. Matching the expansion budget and branching factor does not
match token usage or auxiliary model calls. \rev{At matched cost, best-of-$k$
sampling with the same tournament outperforms \sysname{} at low budgets, and
\sysname{} leads at the higher tested costs (Section~\ref{sec:cost});
this comparison also covers only gpt-5-mini on SWE-bench Verified.
We do not compare against SWE-Replay~\citep{ding2026swereplay}, which reuses
prefixes from archived trajectories; the best-of-$k$ baseline covers the
independent-rollout setting it builds on, but not its retrospective branching.
We also do not compare against the full Parallel-Distill-Refine procedure
of \citet{kim2026scaling}. Thus, the architectural differences discussed in
Section~\ref{sec:related} do not establish an empirical advantage over
these two methods.
Reported costs assign zero monetary cost to the self-hosted reward model,
whose scores guide \sysname{}'s search and are not used by the
single-trajectory or best-of-$k$ baselines. The cost comparisons therefore
understate \sysname{}'s total compute. The reward model's contribution is
not isolated.}
The SWE-Search comparison is
limited to this backend and benchmark, and does not establish the same
advantage across other models or languages. The budget-scaling analysis is
likewise limited to gpt-5-mini on SWE-bench Verified, so whether the
same scaling pattern holds for other models and benchmarks remains open.
Runtime depends on execution conditions, including model serving, tool
execution, and concurrency;
aggregate averages alone cannot identify the source of the observed speedup
or quantify run-to-run variability.

\smallskip
\noindent\textbf{Component attribution and robustness.}
The one-at-a-time ablations each use a single run. They do not measure
interactions among components or variability across repeated runs.
Reconciliation's extra work is not reallocated in its ablation, and we
do not compare it with same-state deduplication that keeps only one history.
Consequently, the observed 3.2-point difference does not isolate the value
of combining evidence from additional computation. We also do not vary the
path window, discount factor, or reward-evaluator model; robustness to
these choices remains unmeasured. The paired confidence intervals across
benchmark tasks quantify task-sampling uncertainty, not repeated-run
variability.

\smallskip

\noindent\textbf{Destructive actions in real-world deployment.}
SWE-bench provides a sandboxed repository environment: actions are confined
to the codebase and executing code does not affect any external state.
In real-world software development, however, an agent may encounter
\emph{destructive actions}---operations whose effects propagate outside the
codebase, such as database writes, network requests, or filesystem changes
beyond the repository.
Such actions cannot be undone by a \texttt{git checkout}, and their
consequences may be difficult or impossible to reverse.
\sysname{}'s state management design assumes that all environment effects
are captured by version control, an assumption that breaks in the presence
of destructive actions.
Extending the framework to high-stakes real-world settings would require
detecting and sandboxing destructive actions before they are executed, a
direction we leave for future work.

\smallskip
\noindent\textbf{Files excluded from version control.}
\sysname{} relies on Git to track codebase state, which means it cannot
detect modifications to files that are excluded from version control via
\texttt{.gitignore}.
If the agent modifies a gitignored file, the change is invisible to the
framework: the state hash computed by \texttt{git write-tree} will not
reflect it, state restoration via \texttt{git checkout} will not revert it,
and the cache may return stale observations for subsequent actions from the
same apparent state.
In practice this limitation is benign for SWE-bench tasks, where the
files relevant to fixing an issue are almost always tracked, but it is a
principled gap in the framework's correctness guarantee for repositories
with significant gitignored state.

%% file: icml/sections/appendix.tex
\section{Implementation Details}
\label{app:impl}

\subsection{Iteration Schedule and Hyperparameters}
\label{sec:iteration-schedule}

\input{icml/tables/hyperparameters}
Table~\ref{tab:hyperparameters} lists the iteration schedule and search
hyperparameters of the main configuration (budget 50). In the scaling study,
each iteration has ten expansions, so budgets 10, 20, 30, 40, and 50 use
one through five iterations, respectively. The final-iteration rules apply
to the last configured iterations at each budget.

\subsection{Action Generation Mechanisms}
\label{sec:actiongen}

At each expansion (Section~\ref{sec:tree}), the search samples $b$ candidate
next actions from the selected node and applies three mechanisms---adapted
from WebOperator~\citep{dihan2025weboperator}---to ensure the resulting
children are diverse, valid, and non-redundant.

\textit{Context variation.}
Rather than sampling the same prompt $b$ times, each sample receives a
distinct prompt context---for example, appending different subsets of
top-ranked relevant files (Appendix~\ref{app:bm25}) to the issue description.
This encourages branches to approach each step from different angles,
increasing the diversity of candidate actions.

\textit{Duplicate action merging.}
Even with context variation, the $b$ parallel samples may produce identical
or near-identical actions. Such duplicates are collapsed into a single
candidate before the corresponding branches are added to the search tree, ensuring that the resulting branches represent
distinct actions rather than sampling redundancy. Consequently, the effective
branching factor may be smaller than the configured value $b$, which avoids spending the expansion budget on redundant branches.

\textit{Invalid-action recovery.}
When a sampled response fails to parse into a valid action, the agent retries
with an error message appended, and only the final valid action is inserted
into the tree. Retry attempts are hidden from the search context: the tree records only successful, intentional actions, keeping the recorded trajectory clean and free of formatting-error noise.

\subsection{Reward Model Implementation}
\label{app:reward-implementation}

For each action, the reward model makes three scoring calls: consistency,
trajectory alignment, and an action-type-specific criterion. Their weighted
combination gives the raw action score. Raw LLM scores are prone to clustered
ties that limit their ability to distinguish candidates~\citep{zheng2023judging};
rather than relying on scoring-token logits or repeated evaluator
sampling~\citep{kwok2026llmverifier,koh2025tree,chae2025webshepherd}, which
respectively require API-level logit access and add inference cost, we
instead adjust the combined score using command execution status, file
relevance, observation length, edit size, and semantic similarity, as
described next.

The action-specific criterion scores reads and searches by information gain, edits by fix
effectiveness, tests by diagnostic value, and submits by termination
readiness. Each scoring call receives the issue description, a truncated
action history (up to a
configurable number of prior steps, with the oldest dropped first if context
is exceeded), the current action and its reasoning, and the observation.
Each call returns an integer in $[0, 100]$ inside a structured
\texttt{<score>} XML tag. The three scores are combined using
action-type-specific weights before the shaping pipeline below produces
the node reward $v(n)$.
The prompt templates are provided in
Section~\ref{app:reward-prompts}.

After the combined LLM score $K_0 \in [0, 100]$ is computed, the
following adjustments are applied in order. All retrieval and similarity
signals are rescaled to $[0,100]$ before blending so that their units match
the LLM score. Let $K$ denote the running adjusted score.

\begin{enumerate}[leftmargin=*]
  \item \textbf{Format/execution penalties.}
        Actions with null commands are multiplied by $0.90$.
        Non-zero return codes (excluding test-expected failures) are multiplied
        by $0.95$.
        Timed-out actions are multiplied by $0.90$.

  \item \textbf{Edit-specific adjustments.}
        For code edits, the reward is blended with BM25 file relevance:
        $0.7 \cdot K + 0.3 \cdot (100\rho_{\mathrm{BM25}})$, where
        $\rho_{\mathrm{BM25}} \in [0,1]$ is the normalized BM25 score of the
        edited file against the issue tokens.
        Large diffs ($>50$ changed lines) apply an exponential penalty
        $e^{-(|\mathrm{diff}|-50)/100}$.

  \item \textbf{Read-specific adjustments.}
        Empty observations are multiplied by $0.70$.
        Observations exceeding 5{,}000 characters are penalized as
        $\max(0.8,\; e^{-(|o|-5000)/3000})$.
        If read files have a pre-computed BM25 relevance score, the reward is
        blended: $0.9 \cdot K + 0.1 \cdot (100\rho_{\mathrm{BM25}})$.

  \item \textbf{Global semantic similarity.}
        A sentence-transformer similarity score $s \in [0,1]$ between the
        action-observation pair and the issue text is blended into the final
        reward: $v(n) = 0.7 \cdot K + 0.3 \cdot (100s)$.
\end{enumerate}

\subsection{Lightweight State Management via Version Control}
\label{app:state-management}

Tree search must restore the repository state associated with any selected
branch. Rather than implementing its own mechanism for tracking and
restoring changed files, as in prior coding-agent search systems~\citep{antoniades2025swesearch},
\sysname{} uses Git directly in the task repository.

Every \texttt{edit} action is recorded immediately as a Git commit. Non-edit
nodes inherit the parent's commit because they do not change tracked content.
Before expanding a selected node, the framework compares its recorded commit
with the active commit and, when necessary, restores it with a single
\texttt{git checkout}; no action replay or file-level reversal is required.

Each node also stores the content-addressed tree hash returned by
\texttt{git write-tree}. Commits with the same tree hash are treated as the
same codebase state, independent of their histories. Action results are cached
by $(\text{state hash},\ \text{action})$, so repeating an action from an
identical state reuses its observation without re-execution.

Because agent-issued version-control commands could corrupt this history,
they are rejected as malformed actions and passed to the retry mechanism
(Section~\ref{sec:tree}). For tracked content, Git handles additions,
deletions, and binary files and provides atomic restoration. Limitations for
external side effects and gitignored files appear in
Appendix~\ref{sec:limitations}.

\subsection{BM25-Based File Ranking}
\label{app:bm25}

At the start of each episode, all source files in the repository are
extracted, tokenized, and indexed with BM25Okapi~\citep{robertson2009bm25}.
The issue description is scored against this index, producing a ranked list
of files with normalized relevance scores in $[0,1]$.

This ranking serves two purposes. First, the relevance scores are used for the
read- and edit-specific reward adjustments described in
Appendix~\ref{app:reward-implementation}. Second, the ranking provides context
variation during action generation. In the primary configuration with $b=2$,
the base prompt is used for one sample, while the top-ranked files are appended
to the other using the retrieval template in Appendix~\ref{app:agent-prompts}.

\subsection{Solution Selection Details}
\label{app:solution-selection}

Solution summaries for tournament voting are generated by an LLM given the
full action-observation trajectory and the resulting code diff.
The summary prompt asks for: root cause identified, files and modules modified,
main fix strategy, edge cases handled, regression risk, and final outcome.
Summaries are cached per action to avoid redundant LLM calls across tournament
rounds.

The composite pre-sort score for tournament seeding is:
\[
  s(n) = 0.8 \cdot \overline{\tilde{v}}(n)
         + 0.1 \cdot \left(1 - \tfrac{\mathrm{order}(n)}{B}\right)
         + 0.1 \cdot \mathbf{1}[\text{LLM-generated}]
         + \epsilon \cdot \overline{\pathval}(n),
\]
where $\mathrm{order}(n)$ is the expansion index at which the action's parent was
expanded, $B$ is the total expansion budget, bars denote scores normalized to
$[0,1]$ over the candidate pool, and $\epsilon$ is a small tiebreaker weight.

\section{Search Algorithm}
\label{app:pseudocode}

Algorithm~\ref{alg:search} gives a schematic of the main search loop described in
Sections~\ref{sec:iterations}--\ref{sec:termination}; Algorithm~\ref{alg:reconcile}
details the cross-path reconciliation procedure it invokes at each iteration
boundary.

\paragraph{Initialization.}
The tree $\mathcal{T}$ starts
from a single root node $n_0$ with an empty observation and the initial
codebase state $\mathcal{C}_0$. The frontier $\mathcal{F}$ initially contains
only $n_0$, and the deferred submit pool $\mathcal{S}$ starts empty. The
expansion budget $B$ is divided into $N$ iterations of $B/N$ expansions each.

\paragraph{Node selection and expansion.}
At each expansion, the search selects the highest-scoring eligible frontier
node, restricted to the current continuation in the final iteration
(Section~\ref{sec:iterations}), and restores the environment to that node's
recorded codebase state via Git if it differs from the active commit
(Appendix~\ref{app:state-management}). It generates $b$ candidate actions
from $n^*$ (Appendix~\ref{sec:actiongen}), deduplicating and retrying failed
generations. Sibling actions are evaluated independently from the selected
parent's recorded repository state. Each action is executed, or served from the cache if an
identical action was already executed from the same state. The
reward model scores the action and resulting observation, and
the child node it produces is added to $\mathcal{F}$. A \texttt{submit}
action instead moves its node directly into $\mathcal{S}$, deferring
termination rather than ending the search (Section~\ref{sec:termination}).

\input{icml/algorithms/search}

\paragraph{Iteration boundary.}
Once the current iteration has completed its expansions, the stopping check
tests whether at least two submitted candidates and one distinct edited
state are available (Table~\ref{tab:hyperparameters}). Otherwise,
cross-path reconciliation enriches
$\mathcal{F}$ (Algorithm~\ref{alg:reconcile}). The frontier is then pruned
to its top-$k$ nodes by path score. Before iteration $N-1$, edited paths take
priority among the $k$ survivors; any remaining slots go to the highest-scoring
unedited paths. Before iteration $N$, pruning retains only the highest-scoring
edited path, or the highest-scoring path overall if none is edited
(Section~\ref{sec:iterations}). Thus, one path is carried into the final
iteration for local refinement. Reconciliation still runs at that boundary.
It can merge two paths sharing a codebase state into the one node carried
forward. These synthesis actions and their scoring calls are additional to
the expansion counter; they are not a free operation under a compute budget.
At a boundary the surviving node initializes the next iteration. In the
final iteration, each expansion replaces the available frontier with its
non-terminating children, so the next selection stays on that continuation.

\paragraph{Termination.}
When the expansion budget is exhausted or the boundary stopping check succeeds,
$\mathcal{S}$ receives a final
round of automated solution augmentation, and the accumulated candidates are
passed to recursive tournament voting (Section~\ref{sec:termination}), which
returns the single selected patch.

\paragraph{Cross-path reconciliation.}
Algorithm~\ref{alg:reconcile} greedily pairs frontier nodes that share an
identical codebase state, considering the closest pairs by tree distance first.
For each pair, it synthesizes one merged node by proposing and executing a
single action from the shared state. The resulting action--observation pair is
scored twice, once against each trajectory's own history. The two scores are
combined by a path-score-weighted average (Section~\ref{sec:merging}).
The merged node is attached to whichever original node gives its
action--observation pair the higher reward, as its sole structural parent.
Thus, the tree retains a single lineage even though two histories informed
the merge.

\input{icml/algorithms/reconciliation}

\FloatBarrier
\Needspace{12\baselineskip}
\section{Additional Quantitative Analysis}
\label{app:stats}

This appendix reports several analyses computed directly from the released
per-instance evaluation logs, referenced from the main text, so they can be
independently regenerated from the released artifact.

\subsection{Reward Shaping}
\label{app:reward-shaping}

\begin{figure}[!h]
\centering
\includegraphics[width=\linewidth]{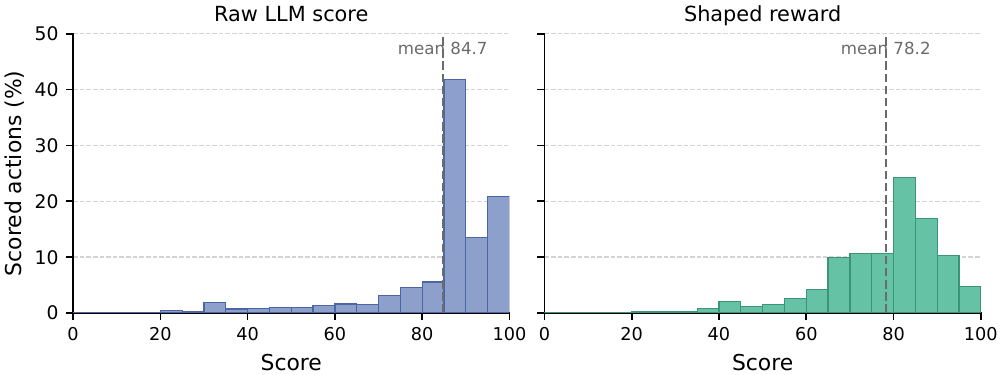}
\caption{Distribution of the raw LLM judge score and the final shaped
reward, across every scored action in the main gpt-5-mini
run (22{,}337 actions, 500 instances). Dashed lines mark each
distribution's mean.}
\label{fig:reward-shaping}
\end{figure}

Appendix~\ref{app:reward-implementation} motivates the shaping pipeline
applied to each type-specific LLM score by noting that raw LLM
judgments are prone to clustered ties~\citep{zheng2023judging}. We check
this directly against the search-tree logs: Figure~\ref{fig:reward-shaping}
compares the raw LLM score against the final shaped reward actually
used for node selection, across all 22{,}337 scored actions in the main
gpt-5-mini run.

The raw score is heavily clustered: 41.9\% of all actions receive a score in
the single 85--90 bin, with a mean of 84.7 and a median of 87.3, consistent
with LLM judges defaulting to a narrow band of high, round-numbered scores
rather than discriminating between candidates. Shaping breaks up this
clustering---the largest bin's share drops to 24.2\% and the mean falls to
78.2---by folding in the format, execution, and semantic-similarity
adjustments of Appendix~\ref{app:reward-implementation}, each of which
depends on the specific action and observation rather than the judge's raw
impression. The result is a reward signal with more usable spread between
candidates that would otherwise receive identical or near-identical raw
scores, which is what path-level and tournament-based selection rely on to
discriminate between them.

\paragraph{Does shaping improve path guidance?}
A less-clustered reward is not automatically a more \emph{useful} one: we
also check whether shaping makes the reward better at pointing toward the
branch that actually resolves the issue. For every terminating node
(agent-issued \texttt{Submit} or system-generated, Section~\ref{sec:termination})
with a recorded pass/fail outcome, we take three increasingly path-aware
scores---the node's own value, an unweighted mean over its full root-to-node
path, and the discounted, windowed path score $\pathval(n)$ of
Section~\ref{sec:tree}---computed once from the raw score and once from the
shaped reward, and ask how often the passing candidate in a pair outscores
the failing one.
Comparisons are restricted to candidate pairs from the \emph{same} tree (194
of 500 instances have both a pass and a fail terminating candidate to
compare; 2{,}671 such pairs in total), since pooling across trees would let a
task's own difficulty, which shifts both scores and the pass rate together,
masquerade as a discrimination signal.

\Needspace{20\baselineskip}
\begin{wrapfigure}{r}{0.5\linewidth}
\centering

\includegraphics[width=\linewidth]{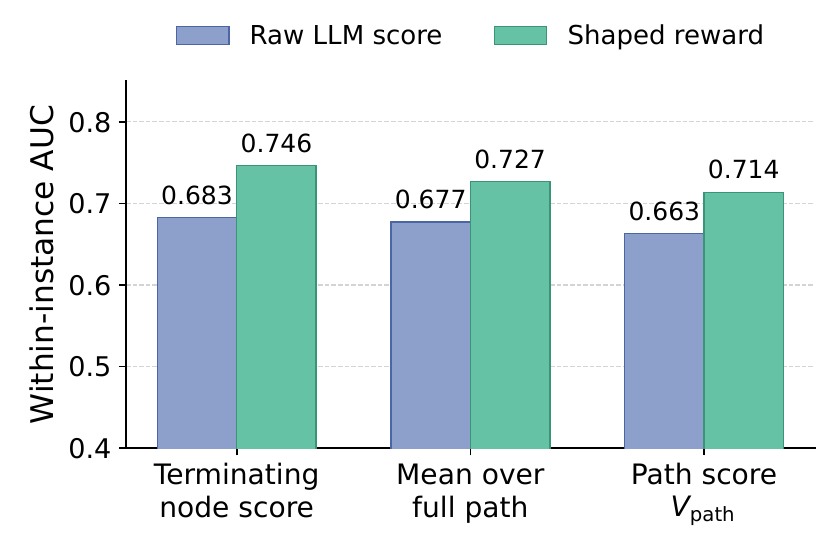}
\caption{Within-instance AUC---how often the passing candidate in a same-tree
pass/fail pair outscores the failing one---for the raw LLM score versus
the shaped reward, at three levels of path aggregation.}
\label{fig:reward-correctness}
\end{wrapfigure}

Figure~\ref{fig:reward-correctness} shows shaping improves this
discrimination at all three aggregation levels, most on the terminating
node's own score (0.683~$\to$~0.746 AUC) and by a smaller, consistent margin
once averaged over the path (0.677~$\to$~0.727; 0.663~$\to$~0.714 for
$\pathval$). A sign test across the 133 instances where the two scores
disagree confirms this is not driven by a handful of large trees: shaping
wins on 85 instances versus 48 for the raw score ($p \approx 0.002$,
two-sided binomial test). The tournament judge selects the resolving
candidate in 80.8\% of its discriminative comparisons
(Section~\ref{sec:error-analysis}). That accuracy uses the pairs encountered
in the tournament, whereas these AUCs use within-tree pass/fail pairs;
their different comparison sets prevent a direct ranking of the two
evaluators from these numbers alone. Both analyses expose selection errors.

\begin{revblock}

\paragraph{Do higher-scored edits produce better patches?}
We compare each edit's score with the test-suite verdict for the code state
it produces. This gives 1{,}928 distinct edited states across 481 tasks.\footnote{We
keep the first edit reaching each state and exclude submissions, merged
actions, cache hits, and edits that leave the state unchanged.
Labels come from patch-candidate evaluations.}
Within each task, we ask whether an edit that produces a passing patch
scores higher than one that produces a failing patch. We also compare
edits proposed from the same parent, so both start with the same code and
interaction history.
Table~\ref{tab:intermediate-scores} shows that raw scores favor passing
edits, with a within-task AUC of 0.586; shaping raises this to 0.669.
Shaping improves within-task AUC by 0.083 (95\% CI: 0.031--0.139),
supporting its benefit beyond the raw evaluator score.
For edits from the same parent, raw and shaped scores favor the passing
patch in 60.5\% and 68.6\% of pairs, respectively.
This measures the correctness of explored edits, rather than the usefulness
of partial edits or non-edit actions.
\end{revblock}
\input{icml/tables/intermediate_scores}
\FloatBarrier

\subsection{Failure-Mode Taxonomy}
\label{app:failure-modes}

\input{icml/tables/failure_taxonomy}
Table~\ref{tab:failure} classifies unresolved instances into empty
submissions (no patch generated) and wrong-but-non-empty patches (a patch was
submitted and applied but did not pass the test suite), for every evaluated
agent on SWE-bench Verified with gpt-5-mini: mini-SWE-agent,
OpenHands, SWE-Search, OpenCode, Claude-Code, and \sysname{}. \sysname{} and
SWE-Search are the only two of the six that never submit an empty patch:
every instance reaches at least one syntactically valid submission, via
automated solution augmentation and deferred termination for \sysname{}, and
via tree search's own fallback candidates for SWE-Search. The four single-trajectory baselines each leave a nontrivial fraction of instances
with no patch at all:
mini-SWE-agent 22/500 (4.4\%), OpenHands 23/500
(4.6\%), OpenCode 3/500 (0.6\%), and Claude-Code 9/500 (1.8\%). For all six
agents, the dominant failure mode among unresolved instances is a
plausible-looking patch that is submitted, applies cleanly, but fails the
held-out test suite.

\Needspace{20\baselineskip}
\subsection{Cache Efficiency}
\label{app:reconciliation-value}

\begin{wrapfigure}{r}{0.50\linewidth}

\centering
\includegraphics[width=\linewidth]{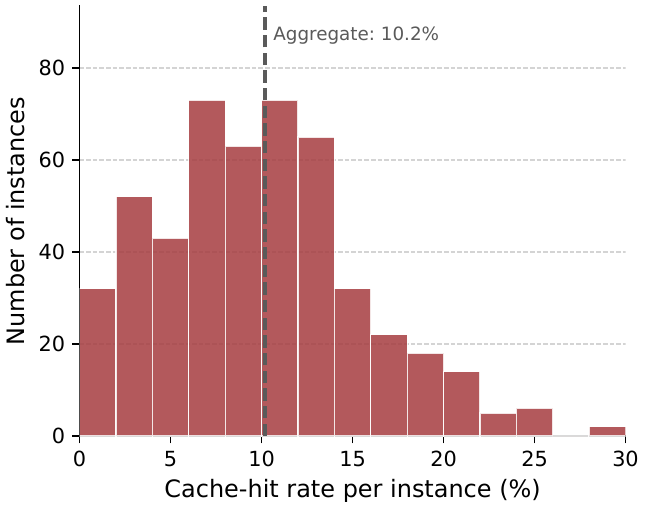}
\caption{Per-instance cache-hit rate, all 500 SWE-bench Verified instances
(main gpt-5-mini run). Dashed line: aggregate rate (10.2\%).}
\label{fig:tree-mechanism}
\end{wrapfigure}

The preceding analyses use the flattened per-instance harness reports; this
one instead walks every instance's raw search-tree log directly, to check
the caching mechanism of Section~\ref{sec:tree} against the logs rather
than the single aggregate rate reported in the main text.

An action whose $(\text{state}, \text{action})$ pair was previously executed
elsewhere in the tree retrieves its observation from cache instead of
executing the action again in the environment (Section~\ref{sec:tree}).
Aggregated over the main gpt-5-mini run,
2{,}378 of 23{,}337 total actions (10.2\%) were cache hits. Figure~\ref{fig:tree-mechanism}
breaks this single aggregate number down per instance and shows the reuse
is spread broadly across nearly every instance rather than concentrated in
a handful of unusually repetitive trees: most instances fall in the 5-15\%
range, and very few see no reuse at all. This makes caching a direct,
tree-structural source of \sysname{}'s cost and runtime advantage over
SWE-Search (Figure~\ref{fig:cost-performance}), on top of any gain from
reward-guided candidate selection itself, and confirms the benefit is a
broad property of the search rather than an artifact of a few
degenerate, highly-repetitive instances.

\subsection{Paired Significance Tests}
\label{app:significance}

Every agent here is scored on the same benchmark instances, so each
comparison is paired: an instance is resolved by both agents, by neither, or
by exactly one. Only that last group says anything about which agent is
better; the concordant instances are uninformative and drop out.
Table~\ref{tab:significance} reports an exact two-sided McNemar test over the
discordant instances for each comparison. For the paired confidence interval,
let $D_i$ be $1$ if only \sysname{} resolves instance $i$, $-1$ if only the
baseline resolves it, and $0$ otherwise. The reported interval, in percentage
points, is $100(\bar D \pm 1.96\,s_D/\sqrt{n})$, where $s_D$ is the sample
standard deviation over all $n$ instances. The narrowest margin is against
Claude-Code, at $+4.4$ points
[$+0.9$, $+7.9$]: positive throughout, but the one comparison the data
constrains only loosely.

\input{icml/tables/significance}

An instance counts as resolved for an agent exactly when it appears in that
agent's resolved list, over the full benchmark rather than the intersection
of the agents' unresolved lists. Those lists are not interchangeable---some
runs separate empty-patch and error cases from ordinary failures and others
fold them together---so intersecting them would drop instances
asymmetrically, discarding the empty-patch and error cases that the
single-trajectory baselines produce and \sysname{} does not, which would
bias the comparison in \sysname{}'s favor.

\subsection{Actions per Outcome}
\label{app:actions-per-outcome}

\input{icml/tables/actions_per_outcome}

Following the steps-per-outcome analysis of single-trajectory agents
in~\citet{kim2026scaling}, Table~\ref{tab:actions-per-outcome} compares
action-model calls on resolved versus unresolved instances (excluding
empty-patch and error/unscored instances, which carry no informative action
count) for mini-SWE-agent and \sysname{}; for \sysname{} this counts every
action across the whole search tree, not just the submitted path. Both agents
take more actions on failures than on resolved instances: 32\% more for
mini-SWE-agent (17.2 vs.\ 13.0) and 21\% more for \sysname{} (88.5 vs.\ 73.4).
This is the intended behavior of the iteration-based budget
(Section~\ref{sec:iteration-schedule}): easy instances resolve early with
fewer actions (median 66 vs.\ 85), and the saved budget goes to harder
instances instead.

\subsection{Token Usage}
\label{app:token-usage}

Table~\ref{tab:token-usage} reports average recorded inference usage per task
over available trajectories on SWE-bench Verified with gpt-5-mini.
We separate coding-model usage from
evaluation-model usage so that the self-hosted reward model's work remains
visible even though it adds no billed API charge. For \sysname{}, the
coding-model counters include action generation, reconciliation, candidate
summaries, and tournament selection. Its evaluation model is Qwen-2.5-7B;
SWE-Search uses gpt-5-mini for evaluation as well as coding.
\sysname{} records 0.700 million coding-model tokens and 2.029 million
reward-model tokens per task, for a total of 2.729 million.

\input{icml/tables/token_usage}

The larger reward-model input count partly reflects the three scoring
calls per evaluation (Appendix~\ref{app:reward-implementation}). To support
prefix caching, the prompts put the shared issue, history, action, and
observation before the criterion-specific instructions
(Appendix~\ref{app:reward-prompts}), yielding a cache-hit rate of 64.5\%. The table reports submitted tokens before cache reuse.

Totals sum the recorded input and output tokens from both model roles.
They include reported prompt tokens regardless of caching. The API expenditure in
Section~\ref{sec:cost} and these token counts describe different aspects of
resource use.

\section{Search Trajectory Walkthrough}
\label{app:qualitative}

\begin{figure}[htbp]
\centering
\begin{subfigure}{\linewidth}
  \centering
  \includegraphics[width=0.90\linewidth]{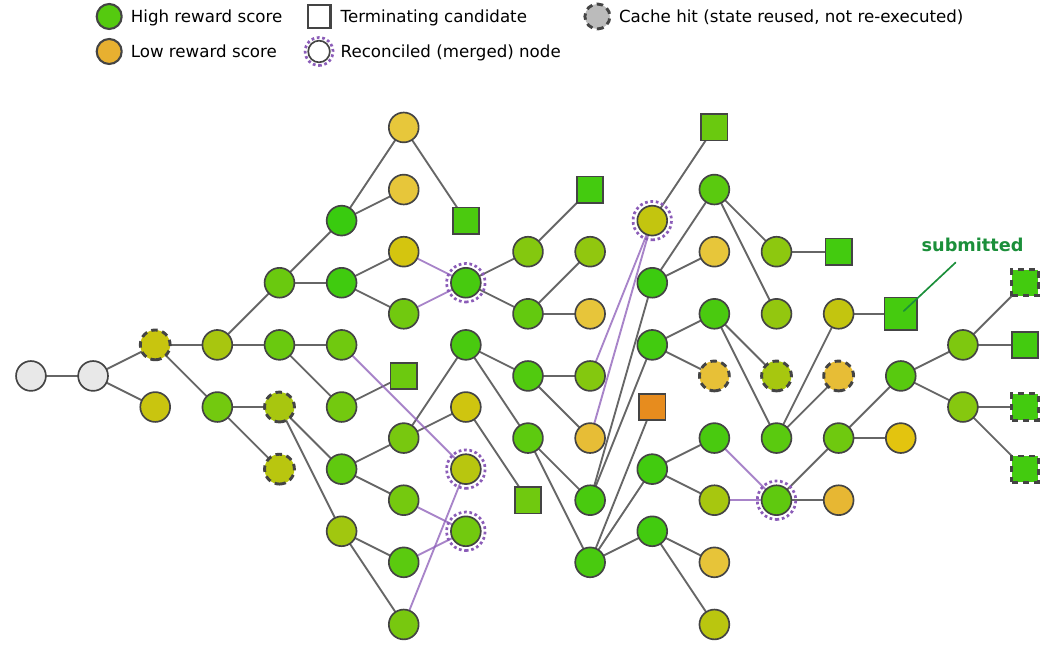}
  \subcaption{Node fill is the reward-model score (green = high, orange/red
  = low); dotted purple rings mark nodes produced by cross-path
  reconciliation, drawn with edges from both merged paths; square nodes
  mark terminating candidates; the enlarged node marks the selected patch.}
  \label{fig:tree-example-a}
\end{subfigure}

\vspace{0.8em}

\begin{subfigure}{\linewidth}
  \centering
  \includegraphics[width=0.90\linewidth]{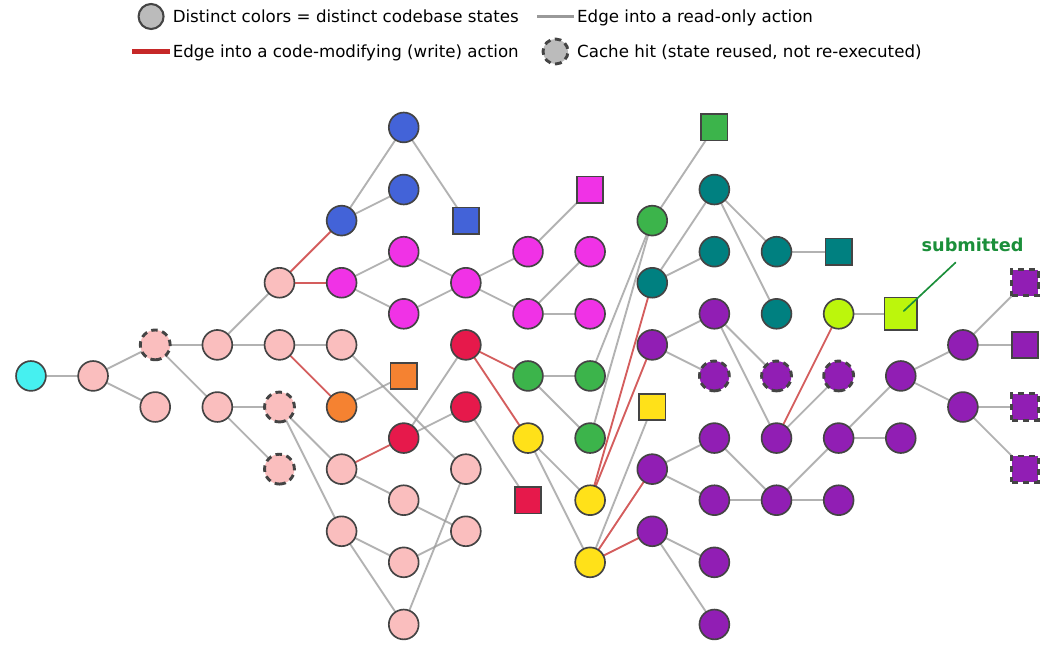}
  \subcaption{Node fill is the codebase state (content-addressed tree
  hash): nodes with identical fill share exactly the same codebase state
  regardless of which action path reached them, and edges are red where the
  action taken modifies code (an ``edit'') rather than only reading or
  searching.}
  \label{fig:tree-example-b}
\end{subfigure}
\caption{The same complete search tree for
\texttt{django\_\_django-13569} (77 nodes, depth 16), colored two ways.}
\label{fig:tree-example}
\end{figure}

To make the search procedure in Section~\ref{sec:tree} and Algorithms~\ref{alg:search}--\ref{alg:reconcile}
concrete, and to show how search continues after early patch submissions,
Figure~\ref{fig:tree-example} visualizes
the complete, unpruned search tree \sysname{} explored for
\texttt{django\_\_django-13569} (gpt-5-mini, budget 50). The
underlying issue is a real SWE-bench Verified bug: calling
\texttt{.annotate(Count(...)).order\_by('?')} on a queryset unexpectedly
folds the random ordering expression into the \texttt{GROUP BY} clause,
breaking the aggregation, because the query compiler's
\texttt{get\_group\_by} does not exclude the \texttt{Random} expression
contributed by \texttt{order\_by('?')}. The eventual fix updates
\texttt{django/db/models/sql/compiler.py} to skip \texttt{Random} expressions
when building \texttt{GROUP BY}.

Panel (a) shows four early terminating candidates at depths 6, 8, 10, and
11, before the end of a search of depth 16 overall. These submissions do
not end the search. Instead, exploration continues through further
cross-path reconciliation (5 events, purple), before reaching the candidate
tournament voting ultimately submits at depth 14, which resolves the
held-out test suite. One
representative reconciliation event merges a branch that was inspecting how
\texttt{Random} expressions are represented (checking for a
\texttt{get\_source\_expressions} method) with a branch that was
independently locating the compiler's \texttt{get\_group\_by} method to
prepare a targeted edit --- two investigations converging on the same fix
from different code-reading angles, combined into one merged node rather
than expanded separately.

Panel (b) makes the git-based state management of Section~\ref{app:state-management}
concrete: the large teal cluster on the left is the shared pre-edit state
that many read-only exploration actions branch from without changing it,
while the large purple cluster on the right (23 of 77 nodes) is the state
reached once a correct-shaped edit is applied, from which many further
read-only verification and test actions branch without creating new states.
Red edges --- comparatively rare against the mostly gray, read-only edges
--- mark exactly where an edit changes the codebase and therefore the state
color; four separate branches independently converge on the same
intermediate state before three separate edit actions from that shared
state all happen to produce the identical purple post-fix state, one
concrete example of the redundant work that caching by (state, action) pair
is designed to avoid on any later action repeated from an already-visited
state.

\FloatBarrier
\subsection{The Submitted Trajectory, Condensed}
\label{app:trajectory-example}

Listing~\ref{lst:trajectory} distills the same instance's actually-submitted
trajectory (30 agent actions in full) down to the handful of moments that
make the underlying git-based state management
(Appendix~\ref{app:state-management}) directly visible: the initial baseline
commit before any action; a backtrack that needs no \texttt{git checkout}
because the target state is already active; two edits that each advance the
commit; and a second backtrack that {\it does} need an explicit
\texttt{git checkout}, this time to a genuinely different, earlier commit,
since the search abandons the second edit and reverts to the state left by
the first; and a final \texttt{git checkout} plus
\texttt{git restore} to the tournament-voting winner's state immediately
before the submitted diff is produced. Reads and searches never appear next
to a commit here because they never advance one: a read/search node's
recorded commit is always identical to its parent's, verified directly
against the released search-tree log. Most of the elided steps are
repeated edit-then-relocate cycles across sibling branches independently
converging on variants of the same fix and fixing the indentation it
initially broke, consistent with the multiple same-purpose edits visible in
Figure~\ref{fig:tree-example}(b).

\input{icml/listings/trajectory_example}

\section{Search Across Increasing Budgets}
\label{app:tree-scaling}

Section~\ref{sec:scaling} shows that \sysname{}'s resolved rate keeps rising
with test-time budget on SWE-bench Verified overall (Figure~\ref{fig:scaling}),
but that aggregate curve averages over instances and cannot show how the
additional budget changes the search on any single issue. Figure~\ref{fig:tree-scaling} makes this concrete for one
instance, \texttt{pytest-dev\_\_pytest-5787}, chosen because its final
submitted patch fails SWE-bench evaluation at budgets 10, 20, 30 and 40 but
passes at 50 (gpt-5-mini), the same five trajectory-independent
runs underlying Figure~\ref{fig:scaling}, and because its search reaches
into its last configured iteration at every budget rather than stopping
early, so the panels visibly use 1, 2, 3, 4, and 5 iterations respectively.
All five trees share a single color map, so the same codebase state---including
the shared initial state at the root---reads as the same color across panels.
The automated-solution-augmentation candidates generated after the search
ends (Section~\ref{sec:termination}) are omitted, leaving only the
trajectories the agent actually explored plus any \texttt{Submit} it issued
itself; the pass/fail badge above each panel gives the harness-verified
outcome of whichever candidate tournament voting ultimately submitted.

\begin{figure}[p]
\centering
\includegraphics[width=\linewidth,height=0.81\textheight,keepaspectratio]{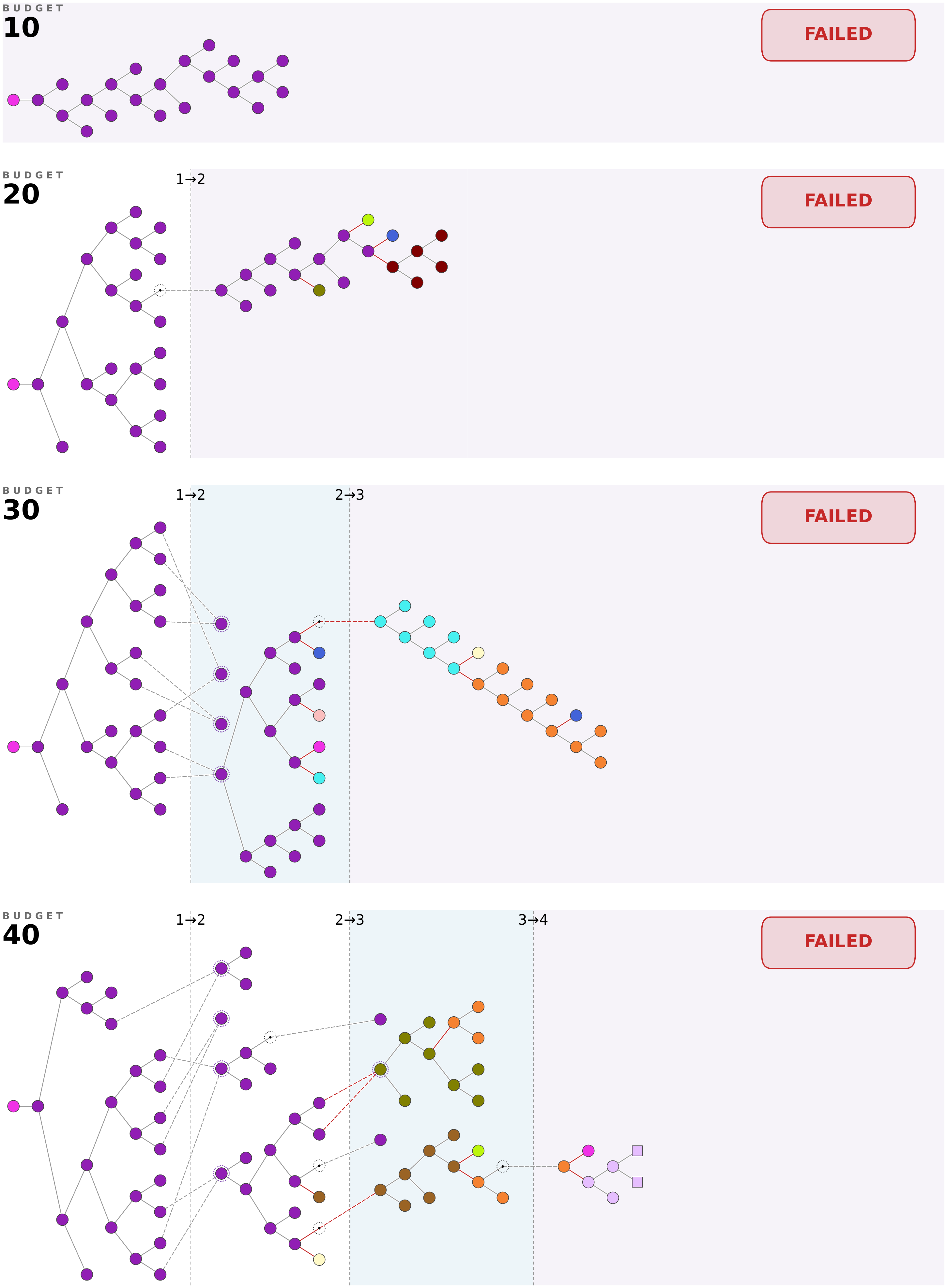}
\caption{The complete search tree for \texttt{pytest-dev\_\_pytest-5787}
(gpt-5-mini) at budgets 10, 20, 30 and 40. Every budget on this page
fails; the search first resolves the issue only at budget 50, overleaf.
Nodes are colored by codebase state, with node shapes, reconciliation rings
and edge colors as in Figure~\ref{fig:tree-example}. Dashed lines mark
inter-iteration boundaries, and an edge is dashed where it crosses one; each
iteration occupies its own band and fans out by depth within that band only.
Dotted circles mark slots a node holds without being drawn there. The last
two bands are shaded because they are entered under different selection
rules: pruning before iteration $N-1$ prioritizes edited paths among $k$
survivors, while pruning before iteration $N$ retains one edited path for
local search (or the highest-scoring path if none is edited). Budget 10 runs
only the final iteration; budget 20 begins at iteration $N-1$ and reaches
the final iteration without an edited path, so the fallback applies.}
\label{fig:tree-scaling}
\end{figure}

\begin{figure}[!ht]\ContinuedFloat
\centering
\includegraphics[width=\linewidth]{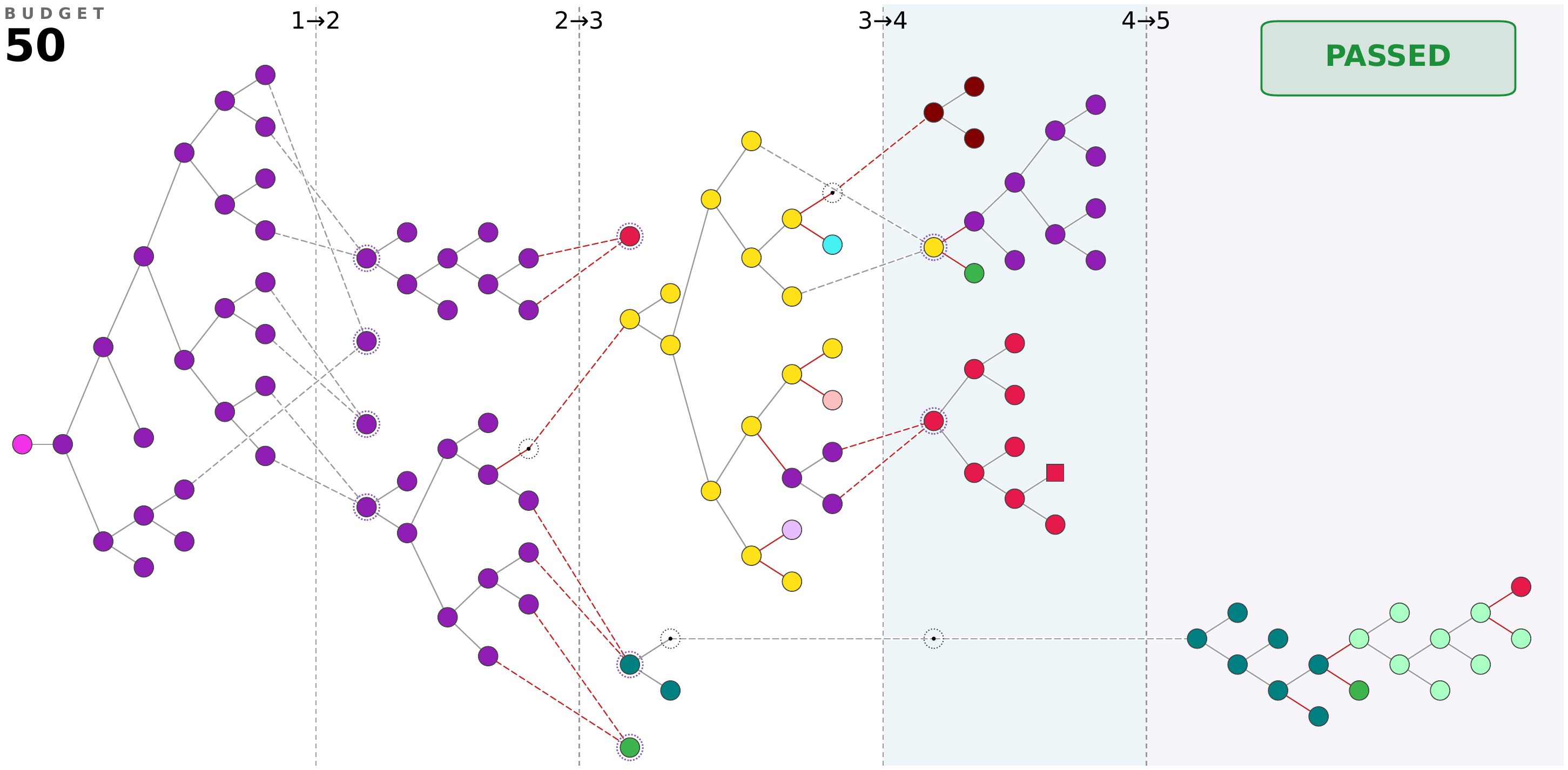}
\caption{(continued) The same search at budget 50, the first budget at which
it resolves the issue. Node size, band geometry and the codebase-state color
map are shared with the preceding page, so the panels are directly
comparable across the two.}
\end{figure}

At budget 10 (22 nodes, one iteration, no reconciliation) the search never
reaches a code edit at all: every action is a read or a search, the tree
never leaves its initial codebase state, and the run is unresolved for want
of any candidate patch. Budget 20 (42 nodes, two iterations, no
reconciliation) produces the first four edits and a handful of distinct
post-edit states, but still issues no \texttt{Submit} of its own and the
augmented candidate it falls back on fails.
At budget 30 (66 nodes, 4 reconciliation events, 10 distinct codebase
states), the tree stays close to the shared pre-edit state through most of
its 3 iterations, reaching only one edit late on, and the resulting
submission fails. At budget 40 (75 nodes, 5 reconciliation events, 11
states), a 4th iteration lets the search commit to an edit earlier and
develop a few more distinct post-edit states, but the submission still
fails. Only at budget 50 (111 nodes, 9 reconciliation events, 21 states)
does a 5th iteration give the tree enough distinct edit attempts---and
enough reconciliation between them---for tournament voting to settle on a
candidate that actually resolves the issue. The three largest budgets each
end in a single chain: the boundary into the last iteration keeps one edit
path and prunes the rest. Budget 20 does not, because it has no edit path
to keep at that boundary yet. The pattern is consistent with
Section~\ref{sec:scaling}'s finding that later iterations keep contributing
new solution paths rather than merely re-ranking a fixed pool.

\FloatBarrier
\section{Agent Prompts}
\label{app:agent-prompts}
\label{app:prompt}

The coding agent uses a system template establishing its role and output
format, and an instance template providing the task-specific context.

\subsection{Coding Agent}

\Needspace{8\baselineskip}
\subsubsection*{System Prompt}

\input{icml/listings/coding_agent_system}

\Needspace{8\baselineskip}
\subsubsection*{Instance Template}

\input{icml/listings/coding_agent_instance}

\Needspace{8\baselineskip}
\subsubsection*{Retrieval Template}

The retrieval template is appended to the instance template for the second
of the two context-varied samples (Appendix~\ref{sec:actiongen}), providing
the top-ranked relevant files as additional context.

\input{icml/listings/coding_agent_retrieval}

\subsection{Cross-Path Reconciliation}

The agent receives the coding-agent system and instance templates, followed
by the shared history and the user message below. Each path placeholder
contains the branch's remaining steps, formatted as \texttt{Action:}
followed by the action text and \texttt{Observation:} followed by its output.

\input{icml/listings/cross_path_reconciliation}

\section{Reward Model Prompts}
\label{app:reward-prompts}

Each reward evaluation uses a consistency prompt, a trajectory-alignment
prompt, and a dedicated action-type prompt.
All prompts share the same input structure (instruction, trajectory, action,
observation) and output format (\texttt{<score>} XML tag containing an
integer in $[0, 100]$); only the evaluation criterion differs.

\Needspace{8\baselineskip}
\subsection*{Consistency}

\input{icml/listings/reward_consistency}

\Needspace{8\baselineskip}
\subsection*{Trajectory Alignment}

\input{icml/listings/reward_trajectory_alignment}

\Needspace{8\baselineskip}
\subsection*{Read Information Gain}

\input{icml/listings/reward_read}

\Needspace{8\baselineskip}
\subsection*{Search Information Gain}

\input{icml/listings/reward_search}

\Needspace{8\baselineskip}
\subsection*{Code Edit Effectiveness}

\input{icml/listings/reward_edit}

\Needspace{8\baselineskip}
\subsection*{Test Feedback Gain}

\input{icml/listings/reward_test}

\Needspace{8\baselineskip}
\subsection*{Termination Readiness}

\input{icml/listings/reward_termination}

%% file: icml/tables/hyperparameters.tex
\begin{table}[tbp]
\centering
\caption{\sysname{}'s iteration schedule and search hyperparameters.}
\label{tab:hyperparameters}
\begin{tabular}{ll}
\toprule
Hyperparameter & Value \\
\midrule
Total expansion budget $B$ & 50 \\
Number of iterations $N$ & 5 \\
Expansions per iteration & 10 \\
Branching factor $b$ & 2 \\
Top-$k$ at pruning & 4 \\
Path score discount $\gamma$ & 0.85 \\
Path score window $W$ & 3 \\
Tournament pool size & $2k = 8$ \\
Deadline reminder threshold & 5 expansions remaining \\
Early-stop submission threshold & 2 terminating candidates \\
Early-stop uniqueness threshold & 1 distinct edited state \\
\bottomrule
\end{tabular}
\end{table}

%% file: icml/algorithms/search.tex
\begin{algorithm}[H]
\footnotesize
\caption{\sysname{} search controller (schematic)}
\label{alg:search}
\begin{algorithmic}[1]
\REQUIRE Issue $\mathcal{I}$, initial codebase $\mathcal{C}_0$, budget $B$,
         iterations $N$ dividing $B$, branching factor $b$, frontier size $k$,
         stopping thresholds $t,t_u$
\ENSURE Selected patch
\STATE Initialise root $n_0$, tree $\mathcal{T}$, frontier $\mathcal{F}\gets\{n_0\}$,
       submit pool $\mathcal{S}\gets\emptyset$
\STATE $e\gets0$, $j\gets1$, $q\gets B/N$
\WHILE{$e<B$ \textbf{and} $\mathcal{F}\ne\emptyset$}
  \STATE $n^*\gets\arg\max_{n\in\mathcal{F}}\pathval(n)$;
         $\mathcal{F}\gets\mathcal{F}\setminus\{n^*\}$
  \STATE $A\gets\textit{DeduplicateAndRetry}(\textit{GenerateActions}(n^*,b,\mathcal{I}))$
  \STATE $\mathcal{C}\gets\emptyset$ \COMMENT{non-terminating children}
  \FOR{each $a\in A$}
    \STATE Restore $n^*$'s recorded repository state
    \STATE $z\gets(\sigma(n^*),a)$ \COMMENT{$\sigma$ is the tracked-state hash}
    \IF{$z$ is cached}
      \STATE $(o,s')\gets\text{cache}[z]$
    \ELSE
      \STATE Execute $a$ from $n^*$'s state; obtain $(o,s')$; cache $(z,o,s')$
    \ENDIF
    \STATE Restore resulting state $s'$ before any state-dependent evaluation
    \STATE Create child $n$ of $n^*$ with $(a,o,s')$; add $n$ to $\mathcal{T}$
    \STATE $v(n)\gets\textit{RewardModel}(a,o,\mathcal{I},\operatorname{history}(n^*))$
    \IF{$\tau(a)=\texttt{submit}$}
      \STATE $\mathcal{S}\gets\mathcal{S}\cup\{n\}$
    \ELSE
      \STATE $\mathcal{C}\gets\mathcal{C}\cup\{n\}$
    \ENDIF
  \ENDFOR
  \IF{$j=N$}
    \STATE $\mathcal{F}\gets\mathcal{C}$ \COMMENT{final iteration follows the selected child locally}
  \ELSE
    \STATE $\mathcal{F}\gets\mathcal{F}\cup\mathcal{C}$
  \ENDIF
  \STATE $e\gets e+1$
  \IF{$e\bmod q=0$ \textbf{and} $j<N$}
    \IF{$|\mathcal{S}|\ge t$ \textbf{and} $D(\mathcal{S})\ge t_u$}
      \STATE \textbf{break} \COMMENT{$D$ counts distinct edited states represented by submits}
    \ENDIF
    \STATE $(\mathcal{F},\mathcal{S})\gets\textit{Reconcile}(\mathcal{F},\mathcal{T},\mathcal{S})$
    \IF{$j=N-2$}
      \STATE $\mathcal{F}\gets\operatorname{top}_k(\mathcal{F})$, ranking edit paths first, then by $\pathval$
    \ELSIF{$j=N-1$}
      \STATE $\mathcal{F}\gets\operatorname{top}_1$ edit path by $\pathval$; use best available path if none edited
    \ELSE
      \STATE $\mathcal{F}\gets\operatorname{top}_k(\mathcal{F})$ by $\pathval$
    \ENDIF
    \STATE $j\gets j+1$
  \ENDIF
\ENDWHILE
\STATE Augment $\mathcal{S}$ with submits for unrepresented edited states
\STATE \RETURN $\textit{TournamentVoting}(\mathcal{S})$
\end{algorithmic}
\end{algorithm}

%% file: icml/algorithms/reconciliation.tex
\begin{algorithm}[H]
\caption{Cross-Path Reconciliation}
\label{alg:reconcile}
\begin{algorithmic}[1]
\REQUIRE Frontier $\mathcal{F}$, tree $\mathcal{T}$, submit candidates $\mathcal{S}$
\ENSURE Frontier $\mathcal{F}'$ and updated submit pool $\mathcal{S}$

\STATE $\mathcal{F}' \leftarrow \mathcal{F}$
\STATE $\mathcal{P} \leftarrow \textit{GreedyDisjointPairs}(\mathcal{F})$
\COMMENT{equal state hash; shortest tree distance first}

\FOR{each reconcilable pair $(n_A, n_B) \in \mathcal{P}$}
  \STATE $n_c\gets\operatorname{LCA}(n_A,n_B)$; restore the pair's shared repository state
  \STATE Construct prompt: shared history to $n_c$, then distinct
         sequences for $n_A$ and $n_B$
  \STATE $a_m \leftarrow \textit{LLM}(\text{``reason across both and decide the best next step''})$
  \STATE Execute $a_m$ once from the shared codebase state of $n_A,n_B$;
         obtain observation $o_m$ and resulting state $s_m$
  \STATE $r_A \leftarrow \textit{RewardModel}(a_m, o_m \mid
         \operatorname{history}(n_A))$
  \STATE $r_B \leftarrow \textit{RewardModel}(a_m, o_m \mid
         \operatorname{history}(n_B))$
  \COMMENT{same realised outcome; no second execution}
  \STATE $w_A \leftarrow \pathval(n_A) /\, (\pathval(n_A) + \pathval(n_B))$;\quad
         $w_B \leftarrow 1 - w_A$
  \STATE $\tilde{v}(m) \leftarrow w_A \cdot r_A + w_B \cdot r_B$
  \STATE $n_{\text{par}} \leftarrow \arg\max_{n_X\in\{n_A,n_B\}} r(m\mid n_X)$
  \COMMENT{single structural parent}
  \STATE Create node $m$ as child of $n_{\text{par}}$; set $\tilde{v}(m)$
  \STATE $\mathcal{F}' \leftarrow \mathcal{F}' \setminus \{n_A,n_B\}$
  \IF{$a_m$ is a \texttt{submit} action}
    \STATE $\mathcal{S}\gets\mathcal{S}\cup\{m\}$
  \ELSE
    \STATE $\mathcal{F}'\gets\mathcal{F}'\cup\{m\}$
  \ENDIF
\ENDFOR

\STATE \RETURN $(\mathcal{F}',\mathcal{S})$
\end{algorithmic}
\end{algorithm}

%% file: icml/tables/intermediate_scores.tex
\begin{table}[H]
\centering

\caption{Intermediate edit-score ranking on SWE-bench Verified
(gpt-5-mini). Pairs contain one passing and one failing edited state;
ties receive half credit. Brackets show 95\% confidence intervals from
5{,}000 bootstrap resamples of tasks. Task counts include only tasks
with passing and failing states to compare.}
\label{tab:intermediate-scores}
\footnotesize
\setlength{\tabcolsep}{4pt}
\begin{tabular}{@{}lrrll@{}}
\toprule
\textbf{Comparison} & \textbf{Pairs} & \textbf{Tasks}
& \textbf{Raw [95\% CI]} & \textbf{Shaped [95\% CI]} \\
\midrule
Within-task AUC & 1{,}292 & 161
& 0.586 [0.530, 0.649] & 0.669 [0.614, 0.724] \\
Sibling-edit accuracy & 86 & 68
& 60.5\% [51.6, 69.8] & 68.6\% [58.6, 78.0] \\
\bottomrule
\end{tabular}
\end{table}

%% file: icml/tables/failure_taxonomy.tex
\begin{wraptable}{r}{0.58\linewidth}

\centering

\caption{Classification of unresolved instances into empty
submissions, wrong-but-non-empty patches, and errors/unscored instances, for
every evaluated agent on SWE-bench Verified with gpt-5-mini.}
\label{tab:failure}
\begin{tabular}{lcccc}
\toprule
\multirow{2}{*}{\textbf{Configuration}} & \multirow{2}{*}{\textbf{Resolved}} & \textbf{Empty} & \textbf{Wrong} & \multirow{2}{*}{\textbf{Error}} \\
 & & \textbf{patch} & \textbf{patch} & \\
\midrule
mini-SWE-agent            & 266 & 22 & 208 & 4 \\
OpenHands                 & 254 & 23 & 223 & 0 \\
SWE-Search                & 274 & 0  & 224 & 2 \\
OpenCode                  & 260 & 3  & 237 & 0 \\
Claude-Code               & 285 & 9  & 205 & 1 \\
\textbf{\sysname{}}                & \textbf{307} & \textbf{0}  & \textbf{193} & \textbf{0} \\
\bottomrule
\end{tabular}
\end{wraptable}

%% file: icml/tables/significance.tex
\begin{table}[H]
\centering

\caption{Paired significance tests for \sysname{} against each baseline.
``Ours'' and ``Base'' count instances resolved only by \sysname{} or only by
the baseline, respectively;
$\Delta$ is the resolved-rate difference in percentage points with a paired
Wald 95\% confidence interval. The $p$ values are from two-sided exact McNemar tests;
all nine comparisons remain significant after Holm correction.}
\label{tab:significance}
\small
\renewcommand{\arraystretch}{1.3}
\begin{tabular}{@{}c llrrrl@{}}
\toprule
& \textbf{Backbone} & \textbf{Baseline} & \textbf{Ours} & \textbf{Base} & $\boldsymbol{\Delta}$ \textbf{[95\% CI]} & $\boldsymbol{p}$ \\
\midrule
\multirow{6}{*}{\rotatebox{90}{Verified}} & \tikz[remember picture,overlay,baseline]{\coordinate (sigvlinetop);}\multirow{4}{*}{gpt-5-mini} & mini-SWE-agent & 63 & 22 & $+8.2$ [+4.7, +11.7] & $9.8\times10^{-6}$ \\
& & SWE-Search & 65 & 32 & $+6.6$ [+2.8, +10.4] & $1.0\times10^{-3}$ \\
& & Claude-Code & 51 & 29 & $+4.4$ [+0.9, +7.9] & 0.0183 \\
& & OpenCode & 76 & 29 & $+9.4$ [+5.5, +13.3] & $5.1\times10^{-6}$ \\
\cmidrule(l){2-7}
& {Qwen-2.5-7B} & mini-SWE-agent & 17 & 1 & $+3.2$ [+1.6, +4.8] & $1.4\times10^{-4}$ \\
\cmidrule(l){2-7}
& {DeepSeek-V4-Flash} & mini-SWE-agent & 74 & 17 & $+11.4$ [+7.8, +15.0] & $1.2\times10^{-9}$ \\
\midrule
\multirow{3}{*}{\rotatebox{90}{\scriptsize Multilingual}} & {gpt-5-mini} & mini-SWE-agent & 68 & 16 & $+17.3$ [+11.7, +23.0] & $8.5\times10^{-9}$ \\
\cmidrule(l){2-7}
& {Qwen-2.5-7B} & mini-SWE-agent & 9 & 0 & $+3.0$ [+1.1, +4.9] & 0.0039 \\
\cmidrule(l){2-7}
& \tikz[remember picture,overlay,baseline]{\coordinate (sigvlinebot);}{DeepSeek-V4-Flash} & mini-SWE-agent & 83 & 16 & $+22.3$ [+16.3, +28.3] & $4.4\times10^{-12}$ \\
\bottomrule
\end{tabular}
\begin{tikzpicture}[remember picture,overlay]
\draw[thin] ([xshift=-4pt,yshift=1.1em]sigvlinetop.north) --
            ([xshift=-4pt,yshift=-0.3em]sigvlinebot.south);
\end{tikzpicture}
\end{table}

%% file: icml/tables/actions_per_outcome.tex
\begin{center}
\begin{minipage}{\linewidth}
\centering
\captionof{table}{Action-model calls per instance on resolved versus
unresolved outcomes, on SWE-bench Verified with gpt-5-mini.
}
\label{tab:actions-per-outcome}
\begin{tabular}{lcccc}
\toprule
\textbf{Agent} & \textbf{Mean actions} & \textbf{Median actions} & \textbf{Mean actions} & \textbf{Median actions} \\
 & \textbf{(resolved)} & \textbf{(resolved)} & \textbf{(unresolved)} & \textbf{(unresolved)} \\
\midrule
mini-SWE-agent & 13.0 & 11.0 & 17.2 & 15.0 \\
{\sysname{}}     & {73.4} & {66.0} & {88.5} & {85.0} \\
\bottomrule
\end{tabular}
\end{minipage}
\end{center}

%% file: icml/tables/token_usage.tex
\begin{table}[htbp]
  \centering
  \caption{Mean recorded inference usage per task over available trajectories
  on SWE-bench Verified
  (gpt-5-mini; tree-search budget 50). Token counts are in millions.
  Coding includes auxiliary calls. SWE-Xplorer's
  evaluator is Qwen-2.5-7B; SWE-Search's evaluator is gpt-5-mini.}
  \label{tab:token-usage}
  \small
  \setlength{\tabcolsep}{5pt}
  \begin{tabular}{lrrrrr}
    \toprule
    & \multicolumn{2}{c}{Coding and auxiliary} & \multicolumn{2}{c}{Evaluation} & Total \\
    \cmidrule(lr){2-3}\cmidrule(lr){4-5}
    Method & Input & Output & Input & Output & tokens \\
    \midrule
    mini-SWE-agent & 0.190 & 0.008 & 0 & 0 & 0.198 \\
    SWE-Search & 0.659 & 0.046 & 0.834 & 0.062 & 1.601 \\
    \sysname{} & 0.657 & 0.043 & 2.005 & 0.024 & 2.729 \\
    \bottomrule
  \end{tabular}
\end{table}

%% file: icml/listings/trajectory_example.tex
\begin{lstlisting}[basicstyle=\ttfamily\scriptsize, breaklines=true, frame=single,
  backgroundcolor=\color{trajbg},
  caption={Condensed trajectory of the submitted patch for
  \texttt{django\_\_django-13569}. \texttt{[git]} lines are framework
  bookkeeping, not agent actions.},
  label={lst:trajectory}]
<PMT><pr_description>
order_by('?') unexpectedly breaking queryset aggregation. Steps to reproduce:
class Thing(models.Model): pass
class Related(models.Model): thing = models.ForeignKey(Thing)
Thing.objects.annotate(rc=Count('related')).order_by('?').values('id','rc')
silently drops the GROUP BY grouping because order_by('?') injects a
Random() expression that get_group_by() folds into the GROUP BY clause.
</pr_description></PMT>

<GIT>[git] Initial commit (repository baseline, before any agent action)</GIT>
<OBS>-> 69e87b473819fadef15cb4438b1314f51fd43460</OBS>

<STEP>[Step 1] READ</STEP>
THOUGHT: I need to inspect the repository to find the Django compiler code
that handles group_by and order_by logic. I'll list files ...
<SH>$</SH> ls -la
<OBS>-> total 132
   drwxrwxrwx  ...  .git
   -rw-r--r--  ...  setup.py
   drwxrwxrwx  ...  django
   drwxrwxrwx  ...  tests
   ... (28 entries total)</OBS>

<STEP>[Step 2] SEARCH</STEP>
THOUGHT: I will locate the SQL compiler file that contains get_group_by ...
<SH>$</SH> grep -R "def get_group_by" -n django || true
<OBS>-> django/db/models/sql/compiler.py:63:    def get_group_by(self, ...)</OBS>

<NOTE>[Steps 3-7, elided] Five more read/search actions, across two sibling
branches, open and re-open get_group_by's implementation from different
angles. The active commit stays at the initial baseline throughout, since
none of these actions touch a tracked file.</NOTE>

<GIT>[git] Backtracking to node ab8484f4-...</GIT><NOTE>
(no checkout needed: this branch's recorded commit already matches the one
currently active -- both are still the initial baseline above)</NOTE>

<NOTE>[Steps 8-12, elided] A first attempt edits compiler.py to skip
Random() expressions with a simpler check than what is eventually
submitted, then spends four steps re-verifying and relocating the edit
across sibling branches before the search abandons this branch.</NOTE>

<STEP>[Step 13] EDIT</STEP>
THOUGHT: I'll modify django/db/models/sql/compiler.py to skip Random()
expressions when adding ORDER BY expressions to the GROUP BY list. I'll
replace the existing for-loop with a version that (1) skips references,
(2) skips aggregates, and (3) recursively detects and skips any Random()
expression sources. I'll perform an in-place edit by reading the file and
rewriting the modified content.
<SH>$</SH> python - <<'PY'
from pathlib import Path
p = Path('django/db/models/sql/compiler.py')
s = p.read_text()
start_marker = 'for expr, (sql, params, is_ref) in order_by:'
end_marker = 'having_group_by = self.having.get_group_by_cols() if self.having else ()'
if start_marker in s and end_marker in s:
    before, rest = s.split(start_marker, 1)
    rest_after = rest.split(end_marker, 1)[1]
    new_block = (
        f"{start_marker}\n"
        f"{indent}if not is_ref:\n"
        f"{indent}    if getattr(expr, 'contains_aggregate', False):\n"
        f"{indent}        continue\n\n"
        # ... recursively checks expr and expr.get_source_expressions() for
        # a Random() instance via a helper _is_random (elided) ...
        f"{indent}    if _is_random(expr):\n"
        f"{indent}        continue\n\n"
        f"{indent}    expressions.extend(expr.get_group_by_cols())\n\n"
    )
    p.write_text(before + new_block + end_marker + rest_after)
    print("patched")
PY
<OBS>-> patched</OBS>

<GIT>[git] Commit changes of the last command.</GIT>
<OBS>-> bc18b3491d8733db22392ea093918cd1021b6b3b</OBS>
<NOTE>(the commit finally advances past the initial baseline: this is the first
action in the transcript that changes a tracked file)</NOTE>

<STEP>[Step 15] EDIT</STEP>
THOUGHT: The previous edit inserted the new logic but messed up indentation
around the order_by loop, which could cause syntax errors. I'll fix the
indentation by replacing the for-loop block with a correctly indented
version so the file remains valid Python.
<SH>$</SH> python - <<'PY'
from pathlib import Path
p = Path('django/db/models/sql/compiler.py')
s = p.read_text()
start = 'for expr, (sql, params, is_ref) in order_by:'
end = 'having_group_by = self.having.get_group_by_cols() if self.having else ()'
if start in s and end in s:
    before, rest = s.split(start, 1)
    middle, after = rest.split(end, 1)
    new_middle = ("for expr, (sql, params, is_ref) in order_by:\n"
        "            if not is_ref:\n"
        # ... re-indents the same skip-aggregate / skip-Random() block from
        # Step 13, this time nested correctly under "if not is_ref:" ...
        "                expressions.extend(expr.get_group_by_cols())\n")
    p.write_text(before + new_middle + end + after)
    print("fixed indentation")
PY
<OBS>-> fixed indentation</OBS>

<GIT>[git] Backtracking to node 89ca17d8-...</GIT>
<SH>$</SH> git checkout bc18b3491d8733db22392ea093918cd1021b6b3b
<NOTE>(the search abandons this indentation fix and reverts to the state right
after Step 13's edit -- a genuinely different commit from the one just
active, so this time the checkout actually changes the working tree, unlike
a forward move onto the branch that was just committed)</NOTE>

<NOTE>[Steps 16-23, elided] Eight more steps across further sibling branches retry
variants of this indentation fix and re-verify the result -- each edit
followed by a commit, each branch switch by a checkout whenever the target
branch's recorded commit differs from the one active just before it.</NOTE>

<STEP>[Step 24] TEST</STEP>
THOUGHT: I'll run a quick flake8-style syntax check by attempting to import
the module to ensure no syntax errors were introduced ...
<SH>$</SH> python -c "import importlib,sys; sys.path.insert(0,''); \
    importlib.import_module('django.db.models.sql.compiler'); print('import OK')"
<OBS>-> import OK</OBS>

<NOTE>[Steps 25-27, elided] One more syntax/compile check and a search over the
existing test suite for tests referencing Random(), order_by('?'), or
get_group_by.</NOTE>

<STEP>[Step 28] TEST</STEP>
THOUGHT: I'll run a focused test script that reproduces the issue described
in the PR: define Thing/Related, run the three queries, and compare GROUP BY
behaviour when ordering by '?' ...
<SH>$</SH> python - <<'PY'
... (defines Thing/Related with an in-memory sqlite DB and runs qs1/qs2/qs3) ...
PY
<OBS>-> qs1: [{'id': 1, 'rc': 2}]
   qs2: [{'id': 1, 'rc': 1}, {'id': 1, 'rc': 1}]
   qs3: [{'id': 1, 'rc': 2}]
   qs3.sql: SELECT ... GROUP BY "testapp_thing"."id" ORDER BY RAND() ASC</OBS>

<NOTE>[Steps 29-30, elided] Two attempts to additionally run the fix under pytest
(unavailable in this environment: "pytest: command not found"), followed by
the search exhausting its remaining budget across ten further backtracking
steps as it finishes visiting sibling branches with no new expansions left.</NOTE>

<GIT>[git] Preparing final output before submission.</GIT>
<SH>$</SH> git checkout 69e87b473819fadef15cb4438b1314f51fd43460 && \
    git restore --source 98d451a883ca04aacd93b86b39c385bf207d23d6 .

<STEP>[Step 31] SUBMIT</STEP>
<SH>$</SH> echo COMPLETE_TASK_AND_SUBMIT_FINAL_OUTPUT && git add -A && git diff --cached
<OBS>-> diff --git a/django/db/models/sql/compiler.py b/django/db/models/sql/compiler.py
   @@ -129,7 +129,24 @@ class SQLCompiler:
                if not is_ref:
   +                if getattr(expr, 'contains_aggregate', False):
   +                    continue
   +                # Skip Random() expressions (they shouldn't affect grouping)
   +                if isinstance(expr, Random):
   +                    continue
                    ...</OBS>
\end{lstlisting}

%% file: icml/listings/coding_agent_system.tex
\begin{lstlisting}
You are a helpful assistant that can interact multiple times with a
computer shell to solve programming tasks. Your response must contain exactly ONE bash code block with ONE command (or commands connected with && or ||).

Include a THOUGHT section before your command where you explain your reasoning process.
Include a COMMAND_TYPE line before your command. It must be exactly one of: [SEARCH], [READ], [EDIT], [TEST], [SUBMIT].
Command types mean:
  READ:   inspect files/directory or look up existing code
  SEARCH: locate files, symbols, or text patterns
  EDIT:   modify code
  TEST:   run tests or verification commands
  SUBMIT: finalize the solution

Format your response as shown in <format_example>.

<format_example>
THOUGHT: Your reasoning and analysis here
COMMAND_TYPE: [READ]

```bash
your_command_here
```
</format_example>

Failure to follow these rules will cause your response to be rejected.
\end{lstlisting}

%% file: icml/listings/coding_agent_instance.tex
\begin{lstlisting}
<pr_description>
Consider the following PR description:
{{task}}
</pr_description>

You are a software engineer interacting continuously with a computer by submitting commands. Your task is to make changes to non-test files in the current directory to fix the issue in a way that is general and consistent with the codebase.

MODIFY:        Regular source code files in /testbed.
DO NOT MODIFY: Tests, configuration files (pyproject.toml, setup.cfg).

Recommended Workflow:
1. Analyse the codebase by finding and reading relevant files.
2. Use the observations to diagnose the issue.
3. Edit the source code to resolve the issue.
4. Verify the fix against relevant project tests.
5. Test edge cases to ensure the fix is robust.

When work is complete, submit with:
  echo COMPLETE_TASK_AND_SUBMIT_FINAL_OUTPUT
\end{lstlisting}

%% file: icml/listings/coding_agent_retrieval.tex
\begin{lstlisting}
<retrieval>
Top {{top_k}} most relevant files from the codebase to help you with the task:

{% for doc in retrieved_docs %}
{{ loop.index }}. {{ doc.file_path }} (relevance score: {{ doc.score }})
{% endfor %}
</retrieval>
\end{lstlisting}

%% file: icml/listings/cross_path_reconciliation.tex
\begin{lstlisting}
From this point, two alternative action sequences were explored.
Your task is to reason across both and decide the best next action.

<path_1>
{path_1_actions_and_observations}
</path_1>

<path_2>
{path_2_actions_and_observations}
</path_2>

Given both trajectories, what is the best next action to take from this point?
\end{lstlisting}

%% file: icml/listings/reward_consistency.tex
\begin{lstlisting}
>> Instruction
{task}

>> Previous Actions and Observations
{trajectory}

>> Current action
{action}

>> Observation
{observation}

You are evaluating a debugging step.

Question:
Does the observation logically follow from the intent expressed in the thought? 

Scoring guidelines:
Assign an integer score from 0 to 100 that reflects how logically consistent the observation is with the intent expressed in the thought. A score of 0 means the observation clearly contradicts the intent expressed in the thought. A score of 100 means the observation fully and unambiguously supports the intent and follows logically from the thought. Use any integer between 0 and 100 to best reflect the degree of consistency.

Output format requirement:

You may include explanations or other text if you want.
However, you MUST include EXACTLY ONE <score>...</score> block.

The <score> block must contain a single INTEGER between 0 and 100 (inclusive).

The final score will be read ONLY from inside the <score> block.
Anything outside the block will be ignored.

For example:
<score>INTEGER</score>
\end{lstlisting}

%% file: icml/listings/reward_trajectory_alignment.tex
\begin{lstlisting}
>> Instruction
{task}

>> Previous Actions and Observations
{trajectory}

>> Current action
{action}

>> Observation
{observation}

You are evaluating whether a debugging step aligns with the overall intent.

Question:
Score how well this step moves toward the trajectory intent.

Scoring guidelines:
Assign an integer score from 0 to 100 that reflects how well this step moves the trajectory toward its intended goal. A score of 0 means the step clearly moves away from or contradicts the trajectory intent. A score of 100 means the step strongly and directly advances the trajectory intent toward the goal. Use any integer between 0 and 100 to best reflect the degree of alignment.

Output format requirement:

You may include explanations or other text if you want.
However, you MUST include EXACTLY ONE <score>...</score> block.

The <score> block must contain a single INTEGER between 0 and 100 (inclusive).

The final score will be read ONLY from inside the <score> block.
Anything outside the block will be ignored.

For example:
<score>INTEGER</score>
\end{lstlisting}

%% file: icml/listings/reward_read.tex
\begin{lstlisting}
>> Instruction
{task}

>> Previous Actions and Observations
{trajectory}

>> Current action
{action}

>> Observation
{observation}

You are evaluating a FILE READ or DIRECTORY INSPECTION step.

Question:
Did this file read or directory inspection provide NEW and USEFUL information for fixing the issue?

Scoring guidelines:
Assign an integer from 0 to 100 reflecting how much new, useful information the file read (or directory inspection) provides:
0 = no useful new information (redundant or irrelevant);
100 = highly valuable, actionable information that directly helps fix the issue. Use any integer between 0 and 100.

You may include explanations or other text if you want.
However, you MUST include EXACTLY ONE <score>...</score> block.
The <score> block must contain a single INTEGER between 0 and 100.
The final score will be read ONLY from inside the <score> block.

For example: <score>INTEGER</score>
\end{lstlisting}

%% file: icml/listings/reward_search.tex
\begin{lstlisting}
>> Instruction
{task}

>> Previous Actions and Observations
{trajectory}

>> Current action
{action}

>> Observation
{observation}

You are evaluating a SEARCH debugging step.

Question:
Did this search provide NEW and USEFUL information for fixing the issue?

Scoring guidelines:
Assign an integer score from 0 to 100 that reflects how much NEW and USEFUL information the search provides.
0 = no useful new information (redundant or irrelevant);
100 = highly valuable new information revealing critical insights relevant to fixing the issue.
Use any integer between 0 and 100.

You may include explanations or other text if you want.
However, you MUST include EXACTLY ONE <score>...</score> block.
The <score> block must contain a single INTEGER between 0 and 100.
The final score will be read ONLY from inside the <score> block.

For example: <score>INTEGER</score>
\end{lstlisting}

%% file: icml/listings/reward_edit.tex
\begin{lstlisting}
>> Instruction
{task}

>> Previous Actions and Observations
{trajectory}

>> Current action
{action}

>> Observation
{observation}

You are evaluating a CODE EDIT debugging step.

Question:
How effective was this code edit in addressing the underlying issue?

Scoring guidelines:
Assign an integer score from 0 to 100 that reflects how effective this code edit was.
0 = clearly harmful, irrelevant, or moves away from fixing the issue;
100 = directly and substantially advances the fix or resolves the issue.
Use any integer between 0 and 100.

You may include explanations or other text if you want.
However, you MUST include EXACTLY ONE <score>...</score> block.
The <score> block must contain a single INTEGER between 0 and 100.
The final score will be read ONLY from inside the <score> block.

For example: <score>INTEGER</score>
\end{lstlisting}

%% file: icml/listings/reward_test.tex
\begin{lstlisting}
>> Instruction
{task}

>> Previous Actions and Observations
{trajectory}

>> Current action
{action}

>> Observation
{observation}

You are evaluating a TESTING debugging step.

Question:
Did this testing step provide meaningful and informative feedback for fixing the issue?

Scoring guidelines:
Assign an integer score from 0 to 100 that reflects how valuable the testing feedback is.
0 = no useful information (redundant test passes with no new insight);
100 = highly informative feedback that significantly improves understanding of the issue.

When assigning the score, consider:
- Whether the test outcome reveals new failures or confirms incorrect behavior.
- Whether the test outcome rules out hypotheses or narrows down the cause of the issue.
- Whether the testing scope meaningfully increases coverage.
- Whether passing tests are informative given prior test results.

You may include explanations or other text if you want.
However, you MUST include EXACTLY ONE <score>...</score> block.
The <score> block must contain a single INTEGER between 0 and 100.
The final score will be read ONLY from inside the <score> block.

For example: <score>INTEGER</score>
\end{lstlisting}

%% file: icml/listings/reward_termination.tex
\begin{lstlisting}
>> Instruction
{task}

>> Previous Actions and Observations
{trajectory}

>> Current action
{action}

>> Observation
{observation}

You are evaluating a TERMINATION / SUBMISSION step.

Question:
Is it appropriate for the agent to terminate and submit the solution at this point?

Scoring guidelines:
Assign an integer score from 0 to 100 that reflects how appropriate this termination decision is.
0 = clearly premature (unresolved errors, failing or unrun tests, unvalidated edits, or missing evidence of correctness);
100 = appropriate termination with strong evidence that the solution is correct and sufficiently validated.

When assigning the score, consider:
- Whether the core issue described in the instruction appears resolved.
- Whether recent code edits were followed by adequate testing.
- Whether test results support correctness rather than uncertainty.
- Whether remaining plausible failure modes were reasonably ruled out.
- Whether additional debugging or refinement would still be necessary.

You may include explanations or other text if you want.
However, you MUST include EXACTLY ONE <score>...</score> block.
The <score> block must contain a single INTEGER between 0 and 100.
The final score will be read ONLY from inside the <score> block.

For example: <score>INTEGER</score>
\end{lstlisting}

%% file: arxiv.bbl
\begin{thebibliography}{27}
\providecommand{\natexlab}[1]{#1}
\providecommand{\url}[1]{\texttt{#1}}
\expandafter\ifx\csname urlstyle\endcsname\relax
  \providecommand{\doi}[1]{doi: #1}\else
  \providecommand{\doi}{doi: \begingroup \urlstyle{rm}\Url}\fi

\bibitem[Aggarwal et~al.(2025)Aggarwal, Kamal, Japesh, Jin, and Sch{\"o}lkopf]{aggarwal2025dars}
Vaibhav Aggarwal, Ojasv Kamal, Abhinav Japesh, Zhijing Jin, and Bernhard Sch{\"o}lkopf.
\newblock Dars: Dynamic action re-sampling to enhance coding agent performance by adaptive tree traversal.
\newblock In \emph{Proceedings of the 63rd Annual Meeting of the Association for Computational Linguistics (Volume 1: Long Papers)}, pp.\  19808--19855, 2025.

\bibitem[{Anomaly}(2026)]{opencode}
{Anomaly}.
\newblock {OpenCode}: The open source ai coding agent.
\newblock \url{https://github.com/anomalyco/opencode}, 2026.
\newblock Software, accessed September 2, 2026.

\bibitem[{Anthropic}(2026)]{claudecode}
{Anthropic}.
\newblock {Claude Code}.
\newblock \url{https://github.com/anthropics/claude-code}, 2026.
\newblock Software, accessed September 2, 2026.

\bibitem[Antoniades et~al.(2025)Antoniades, {\"O}rwall, Zhang, Xie, Goyal, and Wang]{antoniades2025swesearch}
Antonis Antoniades, Albert {\"O}rwall, Kexun Zhang, Yuxi Xie, Anirudh Goyal, and William Wang.
\newblock Swe-search: Enhancing software agents with monte carlo tree search and iterative refinement.
\newblock In \emph{International Conference on Learning Representations}, volume 2025, pp.\  64485--64515, 2025.

\bibitem[Chae et~al.(2026)Chae, Kim, Cho, Kim, Moon, Hwangbo, Lim, Kim, Hwang, Gwak, et~al.]{chae2025webshepherd}
Hyungjoo Chae, Seonghwan Kim, Junhee Cho, Seungone Kim, Seungjun Moon, Gyeom Hwangbo, Dongha Lim, Minjin Kim, Yeonjun Hwang, Minju Gwak, et~al.
\newblock Web-shepherd: Advancing prms for reinforcing web agents.
\newblock \emph{Advances in Neural Information Processing Systems}, 38:\penalty0 63314--63356, 2026.

\bibitem[Dihan et~al.(2025)Dihan, Hashem, Ali, and Parvez]{dihan2025weboperator}
Mahir~Labib Dihan, Tanzima Hashem, Mohammed~Eunus Ali, and Md~Rizwan Parvez.
\newblock Weboperator: Action-aware tree search for autonomous agents in web environment.
\newblock \emph{arXiv preprint arXiv:2512.12692}, 2025.

\bibitem[Ding \& Zhang(2026)Ding and Zhang]{ding2026swereplay}
Yifeng Ding and Lingming Zhang.
\newblock Swe-replay: Efficient test-time scaling for software engineering agents.
\newblock \emph{arXiv preprint arXiv:2601.22129}, 2026.

\bibitem[Ehrlich et~al.(2025)Ehrlich, Brown, Juravsky, Clark, R{\'e}, and Mirhoseini]{ehrlich2025codemonkeys}
Ryan Ehrlich, Bradley Brown, Jordan Juravsky, Ronald Clark, Christopher R{\'e}, and Azalia Mirhoseini.
\newblock Codemonkeys: Scaling test-time compute for software engineering.
\newblock \emph{arXiv preprint arXiv:2501.14723}, 2025.

\bibitem[Jimenez et~al.(2024)Jimenez, Yang, Wettig, Yao, Pei, Press, and Narasimhan]{jimenez2024swebench}
Carlos~E Jimenez, John Yang, Alexander Wettig, Shunyu Yao, Kexin Pei, Ofir Press, and Karthik Narasimhan.
\newblock Swe-bench: Can language models resolve real-world github issues?
\newblock In \emph{International Conference on Learning Representations}, volume 2024, pp.\  54107--54157, 2024.

\bibitem[Kim et~al.(2026)Kim, Yang, Niu, Zhang, Zhu, Helenowski, Silva, Chen, Iyer, Zaheer, Fried, Hajishirzi, Arora, Salakhutdinov, Synnaeve, and Goyal]{kim2026scaling}
Joongwon Kim, Wannan Yang, Kelvin Niu, Hongming Zhang, Yun Zhu, Eryk Helenowski, Ruan Silva, Zhengxing Chen, Srini Iyer, Manzil Zaheer, Daniel Fried, Hannaneh Hajishirzi, Sanjeev Arora, Ruslan Salakhutdinov, Gabriel Synnaeve, and Anirudh Goyal.
\newblock Scaling test-time compute for agentic coding.
\newblock In \emph{Third Conference on Language Modeling}, 2026.
\newblock URL \url{https://openreview.net/forum?id=J9kWWkRzUM}.

\bibitem[Koh et~al.(2025)Koh, McAleer, Fried, and Salakhutdinov]{koh2025tree}
Jing~Yu Koh, Stephen~Marcus McAleer, Daniel Fried, and Ruslan Salakhutdinov.
\newblock Tree search for language model agents.
\newblock \emph{Transactions on Machine Learning Research}, 2025.
\newblock ISSN 2835-8856.
\newblock URL \url{https://openreview.net/forum?id=QF0N3x2XVm}.

\bibitem[Kwok et~al.(2026)Kwok, Li, Atreya, Liu, Jiang, Finn, Pavone, Stoica, and Mirhoseini]{kwok2026llmverifier}
Jacky Kwok, Shulu Li, Pranav Atreya, Yuejiang Liu, Yixing Jiang, Chelsea Finn, Marco Pavone, Ion Stoica, and Azalia Mirhoseini.
\newblock {LLM}-as-a-verifier: A general-purpose verification framework.
\newblock In \emph{COLM 2026 The 2nd Workshop on Lifelong Agents: Learning, Aligning, and Evolving}, 2026.
\newblock URL \url{https://openreview.net/forum?id=cMipVV8wEo}.

\bibitem[Robertson \& Zaragoza(2009)Robertson and Zaragoza]{robertson2009bm25}
Stephen Robertson and Hugo Zaragoza.
\newblock The probabilistic relevance framework: Bm25 and beyond.
\newblock \emph{Foundations and trends{\textregistered} in information retrieval}, 4\penalty0 (1-2):\penalty0 1--174, 2009.

\bibitem[Snell et~al.(2025)Snell, Lee, Xu, and Kumar]{snell2024scaling}
Charlie Snell, Jaehoon Lee, Kelvin Xu, and Aviral Kumar.
\newblock Scaling llm test-time compute optimally can be more effective than scaling parameters for reasoning.
\newblock In \emph{International Conference on Learning Representations}, volume 2025, pp.\  10131--10165, 2025.

\bibitem[Soni et~al.(2026)Soni, Ghosh, Bhargava, Chen, and Dutta]{soni2026swetester}
Aditya~Bharat Soni, Rajat Ghosh, Vaishnavi Bhargava, Valerie Chen, and Debojyoti Dutta.
\newblock Swe-tester: Training open-source llms for issue reproduction in real-world repositories.
\newblock \emph{arXiv preprint arXiv:2601.13713}, 2026.

\bibitem[Team(2024)]{qwen2.5}
Qwen Team.
\newblock Qwen2.5: A party of foundation models, September 2024.
\newblock URL \url{https://qwenlm.github.io/blog/qwen2.5/}.

\bibitem[Wang et~al.(2024)Wang, Gao, Meng, Peng, Hu, Lin, and Gao]{wang2024aegis}
Xinchen Wang, Pengfei Gao, Xiangxin Meng, Chao Peng, Ruida Hu, Yun Lin, and Cuiyun Gao.
\newblock Aegis: An agent-based framework for general bug reproduction from issue descriptions.
\newblock \emph{arXiv preprint arXiv:2411.18015}, 2024.

\bibitem[Wang et~al.(2025)Wang, Li, Song, Xu, Tang, Zhuge, Pan, Song, Li, Singh, et~al.]{wang2024openhands}
Xingyao Wang, Boxuan Li, Yufan Song, Frank~F Xu, Xiangru Tang, Mingchen Zhuge, Jiayi Pan, Yueqi Song, Bowen Li, Jaskirat Singh, et~al.
\newblock Openhands: An open platform for ai software developers as generalist agents.
\newblock In \emph{International Conference on Learning Representations}, volume 2025, pp.\  65882--65919, 2025.

\bibitem[Xia et~al.(2024)Xia, Deng, Dunn, and Zhang]{xia2024agentless}
Chunqiu~Steven Xia, Yinlin Deng, Soren Dunn, and Lingming Zhang.
\newblock Agentless: Demystifying llm-based software engineering agents.
\newblock \emph{arXiv preprint arXiv:2407.01489}, 2024.

\bibitem[Xu et~al.(2026{\natexlab{a}})Xu, Lin, Xue, Wang, Xu, Wu, Zhang, Lin, Dong, Ling, et~al.]{xu2026deepseek}
Anyi Xu, Bangcai Lin, Bing Xue, Bingxuan Wang, Bingzheng Xu, Bochao Wu, Bowei Zhang, Chaofan Lin, Chen Dong, Chenchen Ling, et~al.
\newblock Deepseek-v4: Towards highly efficient million-token context intelligence.
\newblock \emph{arXiv preprint arXiv:2606.19348}, 2026{\natexlab{a}}.

\bibitem[Xu et~al.(2026{\natexlab{b}})Xu, Qi, Su, Ye, Lakkaraju, Kakade, and Du]{xu2026bes}
Guowei Xu, Zhenting Qi, Huangyuan Su, Weirui Ye, Himabindu Lakkaraju, Sham~M Kakade, and Yilun Du.
\newblock Self-improving language models with bidirectional evolutionary search.
\newblock \emph{arXiv preprint arXiv:2605.28814}, 2026{\natexlab{b}}.

\bibitem[Yang et~al.(2024)Yang, Jimenez, Wettig, Lieret, Yao, Narasimhan, and Press]{yang2024sweagent}
John Yang, Carlos Jimenez, Alexander Wettig, Kilian Lieret, Shunyu Yao, Karthik Narasimhan, and Ofir Press.
\newblock Swe-agent: Agent-computer interfaces enable automated software engineering.
\newblock \emph{Advances in Neural Information Processing Systems}, 37:\penalty0 50528--50652, 2024.

\bibitem[Yang et~al.(2026)Yang, Lieret, Jimenez, Wettig, Khandpur, Zhang, Hui, Press, Schmidt, and Yang]{yang2026swe}
John Yang, Kilian Lieret, Carlos Jimenez, Alexander Wettig, Kabir Khandpur, Yanzhe Zhang, Binyuan Hui, Ofir Press, Ludwig Schmidt, and Diyi Yang.
\newblock Swe-smith: Scaling data for software engineering agents.
\newblock \emph{Advances in Neural Information Processing Systems}, 38, 2026.

\bibitem[Yao et~al.(2023{\natexlab{a}})Yao, Yu, Zhao, Shafran, Griffiths, Cao, and Narasimhan]{yao2023tot}
Shunyu Yao, Dian Yu, Jeffrey Zhao, Izhak Shafran, Tom Griffiths, Yuan Cao, and Karthik Narasimhan.
\newblock Tree of thoughts: Deliberate problem solving with large language models.
\newblock \emph{Advances in neural information processing systems}, 36:\penalty0 11809--11822, 2023{\natexlab{a}}.

\bibitem[Yao et~al.(2023{\natexlab{b}})Yao, Zhao, Yu, Du, Shafran, Narasimhan, and Cao]{yao2023react}
Shunyu Yao, Jeffrey Zhao, Dian Yu, Nan Du, Izhak Shafran, Karthik~R Narasimhan, and Yuan Cao.
\newblock React: Synergizing reasoning and acting in language models.
\newblock In \emph{The Eleventh International Conference on Learning Representations}, 2023{\natexlab{b}}.
\newblock URL \url{https://openreview.net/forum?id=WE_vluYUL-X}.

\bibitem[Zheng et~al.(2023)Zheng, Chiang, Sheng, Zhuang, Wu, Zhuang, Lin, Li, Li, Xing, et~al.]{zheng2023judging}
Lianmin Zheng, Wei-Lin Chiang, Ying Sheng, Siyuan Zhuang, Zhanghao Wu, Yonghao Zhuang, Zi~Lin, Zhuohan Li, Dacheng Li, Eric Xing, et~al.
\newblock Judging llm-as-a-judge with mt-bench and chatbot arena.
\newblock \emph{Advances in neural information processing systems}, 36:\penalty0 46595--46623, 2023.

\bibitem[Zhou et~al.(2024)Zhou, Yan, Shlapentokh-Rothman, Wang, and Wang]{liu2023lats}
Andy Zhou, Kai Yan, Michal Shlapentokh-Rothman, Haohan Wang, and Yu-Xiong Wang.
\newblock Language agent tree search unifies reasoning, acting, and planning in language models.
\newblock In \emph{Forty-first International Conference on Machine Learning}, 2024.
\newblock URL \url{https://openreview.net/forum?id=njwv9BsGHF}.

\end{thebibliography}
